\PassOptionsToPackage{hyphens}{url}
\documentclass[11pt]{article}
\usepackage[final]{acl}
\def\NamedAuthor{}
\usepackage{times}
\usepackage{latexsym}
\usepackage[T1]{fontenc}
\usepackage[utf8]{inputenc}
\usepackage{microtype}
\usepackage{graphicx}
\usepackage{float}
\usepackage{placeins}
\usepackage{booktabs,amsmath,amssymb,xcolor,url,longtable,array}

\renewcommand{\dblfloatpagefraction}{0.8}
\newcommand{\dsl}{\textsc{dsl}}
\newcommand{\sys}[1]{\texttt{#1}}
\newcommand{\ci}[3]{$#1\,[#2,\,#3]$}
\DeclareUrlCommand\srcraw{}
\DeclareRobustCommand{\src}{\srcraw}  % robust: usable inside captions

\title{Distilling Small Query Planners for Catalog Search:\\
What Should the Training Data Contain?}
\ifdefined\NamedAuthor\author{Tamas Madl \and Stephanie Gross \and Brigitte Krenn\\
  Austrian Research Institute for Artificial Intelligence (OFAI), Vienna, Austria}
\else\author{Anonymous ACL submission}\fi
\date{}
\begin{document}
\maketitle
\begin{abstract}
Catalog search needs natural-language requests translated into executable queries in a proprietary query language,
and operators often prefer a small planner they can host themselves. We distill teacher queries into 9B and 27B
planners for a commercial accommodation catalog and test the frozen training recipes on a sealed test set of 400 new
requests with source-backed labels. Distillation raises exact result-set accuracy by 9.4 percentage points (95\,\% CI
$[6.0, 12.8]$) at 9B and 6.1 $[3.6, 8.7]$ at 27B, and per-request F1 by 13.2 and 9.3 points. The improvement at 9B
remains significant after adjusting for multiple comparisons in a pre-registered test, is consistent across three
training seeds and holds after an expert-adjudicated label audit. The 27B student is within half a point of a frontier
API model, and the 9B student needs 3.75$\times$ fewer GPU-seconds per request than the 27B student; a ternary 27B
student matches the 16-bit one with 6.9\,GiB of weights. We then ask
what the training data should contain and how distillation combines with deterministic rewrite rules. Training queries that spell out catalog-specific alternatives do not help by themselves: the
student copies, for example, the expanded location alternatives but omits the conditions that restrict them.
Deleting them before the rewrite rules recovers most of its losses and makes it the most accurate 27B student. Adding
the alternatives with deterministic rules at serving time instead complements distillation, widening the lead of the 9B student over its base by a further 4.6 points $[2.1, 7.2]$.
\end{abstract}

\section{Introduction}
\label{sec:intro}
This work comes from an industry--research collaboration with a hospitality software provider that builds catalog
search for its customers. The provider plans to integrate a distilled query planner into its product to lower
cost and improve data privacy and control. The planner must produce executable queries for the existing search
interface, return complete result sets and be adaptable to future customer catalogs. One query lets the search engine
evaluate the whole catalog without requiring an LLM to process each record. Before integration, we measure the accuracy and serving cost of candidate planners on an accommodation catalog of the
provider.

\begin{figure*}[t]
\centering
\includegraphics[width=\textwidth]{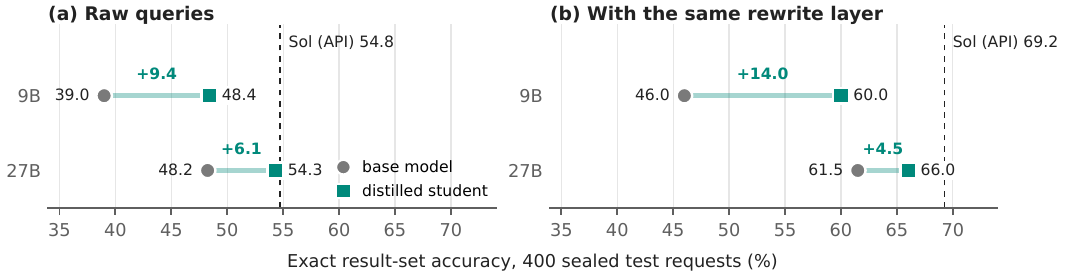}
\caption{\textbf{Distillation improves both planners.} Exact accuracy on 400 sealed test requests, raw and
with the rewrite layer (+layer, \S\ref{sec:layer}); students are five-fold means. At 9B the layer widens
the distillation gain from 9.4 to 14.0 points (pre-registered interaction $+4.6$ $[+2.1,\,+7.2]$); at 27B the two
partly overlap. Dashed: frontier API model.}
\label{fig:interface}
\end{figure*}

Distillation from a stronger teacher is the natural way to build such a planner. It raises a design question that
public text-to-SQL benchmarks rarely expose: \textbf{what should the training data contain?} A teacher query can be
compact and leave catalog-specific alternatives, such as searching every field that may hold a place name, to
deterministic rules applied at serving time. Or it can spell these alternatives out so that the student learns them.
Spelling them out carries a risk: a student that imitates a correct query only in part may learn an alternative
without the condition that makes it valid. Other additions, such as hard negatives or targets for a second schema,
raise the same question.

We study these questions on a commercial accommodation catalog of 781 records, queried through a proprietary
language. We distill 9B and 27B planners from teacher queries and confirm the frozen recipes on 400 sealed test
requests (Figure~\ref{fig:interface}). We contribute (i) evidence from a pre-registered test, three training seeds and
an expert-adjudicated label audit that distillation gives small, self-hostable planners reliable gains
(\S\ref{sec:supervision}); (ii) a tested explanation of why training queries that spell out alternatives do not help by themselves
(\S\ref{sec:absorb}); and (iii) the serving trade-offs between 9B, 27B, 4-bit and ternary students
(\S\ref{sec:transfer}). Appendix Table~\ref{tab:claims} lists the main claims with
their evidence.

\section{Task, data and evaluation}
\label{sec:setup}
\subsection{Planners and supervision}
\label{sec:planners}
The planner translates each request into one query in the catalog search \dsl{}, which is executed over an
Elasticsearch index of property records with structured fields and free-text descriptions. Queries combine exact
filters on structured fields and lexical phrase matches on text fields. The \dsl{} also has embedding-based predicates; the shared
prompt excludes them, so that result sets do not depend on a retrieval threshold, and the students almost never use them (at most 2 of 400 test queries per checkpoint; 9B
base: 83). The executor is frozen across all systems. For example, ``Are there any chalets in M\'eribel
Village with 2 bathrooms?'' becomes a conjunction of a building-type filter, a sub-resort phrase match and a bathroom filter (Appendix~\ref{app:example}).

Students are LoRA adapters \citep{hu2022lora} on Qwen3.5-9B and Qwen3.8-27B \citep{qwen2026modelcards}, trained to
generate the query for a request under a shared system prompt. Training targets are teacher queries, mainly from
Kimi-K3 \citep{moonshot2026kimik3}, chosen for accuracy and cost in an 89-request pilot; Kimi-K3 wrote 97\,\% of the
27B targets, and GPT-OSS-120B \citep{openai2025gptoss} wrote the rest, for requests where no Kimi-K3 query passed. A
teacher query enters the training data only if its execution reproduces the labeled result set of the training request, a
form of rejection sampling \citep{zelikman2022star,singh2024restem}. Because the filter checks a single index, it can
admit queries that are right for the wrong reason \citep{guu2017language,zhong2020testsuite}. Failed training requests
were retried up to six times with feedback summarizing missed and extra records; labels of held-out requests were never used. The 27B student ends with a short \emph{correction stage}: Sol \citep{openai2026gpt56}, a frontier API
model, rewrote targets for 130 training requests with feedback on missed and extra records, and the student is trained
for 32 more updates on the 35 that passed the filter. We call the training data, prompt and hyperparameters of a student its \emph{recipe}. Table~\ref{tab:systems} names the configurations; Appendix~\ref{app:exposure} records full exposure.

\begin{table}[t]\centering\small
\setlength{\tabcolsep}{4pt}\begin{tabular}{@{}p{1.85cm}p{4.15cm}r@{}}\toprule
Name & Training data per fold & Updates \\\midrule
Base & none (shared prompt) & 0 \\
9B student & 241--250 catalog requests & 64 \\
27B student & 162--171 catalog requests plus translations; then 18--24 corrected targets & 256 + 32 \\
Place-expanded student & 27B student rows (177--186 requests), place-expanded targets & +64 \\
Compact continuation & the same rows, compact targets & +64 \\
SQL adapter & 1,024 Spider requests & 256 \\
\bottomrule
\end{tabular}
\caption{Configurations named in the main text. Students are trained in five family-grouped folds, on the requests of
the other four folds whose teacher query passed the filter; SQL adapters are single checkpoints.}
\label{tab:systems}\end{table}

\subsection{Development and test sets}
\label{sec:data}
Both sets contain English requests with explicit, checkable conditions, for example ``40--65\,m$^2$'' rather than
``about 50\,m$^2$''. Gemini 2.5 Flash \citep{comanici2025gemini} generated the 457 development requests from one
prompt with per-category quotas, for example needs of user groups, synonyms, spelling variants, negations, optional
properties (labeled as required) and combinations of up to six conditions. To find the reference
set for each request, Astra \citep{openai2026astra} translated the request into explicit requirements and extracted facts, with verbatim
quotes and source fields, from all 781 catalog records. A deterministic evaluator applied the requirements to these
facts for all $457\times781$ pairs, so a corrected fact or rule updates every affected label. The 321 requests without
unresolved evidence or interpretation (243 nonempty and 78 empty reference sets) form the development set. Related
requests, such as paraphrases of one source request, form a \emph{family} (249 families); the five folds keep families together, so no checkpoint predicts a request whose family it trained on.

Because the development requests were reused for selection, we froze all recipes and tested them on a sealed test set
of 400 new requests, none related to another (each forms its own family), with 300 nonempty and 100 empty reference sets. Astra generated 988 candidate
requests with a new prompt and a seeded coverage plan: 60\,\% follow the frequency of condition types in the
development requests and 40\,\% are harder cases, such as alternatives, exclusions and numeric boundaries. Candidates
were checked for duplicates against all 44,278 earlier request texts. Two independent interpreters (Claude Sonnet~5,
\citealp{anthropic2026sonnet5}; DeepSeek~V4~Pro, \citealp{deepseek2026v4}) translated each request into explicit
requirements, and Claude Opus~5.5 \citep{anthropic2026opus55} adjudicated disagreements; where a request introduced a
condition that the existing facts did not cover, DeepSeek~V4~Pro and Gemini~3.8 Flash extracted the missing facts from
the records. None of these models, nor Astra, is evaluated as a teacher or comparator on the test set. Of the 988 candidates, 658
could be resolved under the label policy, and the 400 were drawn from these with a fixed quota of 300 nonempty and
100 empty requests. The test set therefore measures new, resolvable requests on the same catalog and label policy; it
is not a sample of live traffic.

\subsection{Evaluation}
\label{sec:fresh}
\paragraph{Metrics.} The primary, pre-registered metric is exact result-set accuracy: a prediction counts only if
its result set equals the reference exactly, with no top-$k$ cutoff, and queries that fail to parse or execute
count as wrong. As in text-to-SQL execution accuracy, a result with ten
of eleven correct records scores zero. We therefore also report mean per-request F1 between the
returned and reference sets, assigning a score of 1 when both sets contain identical record IDs, including when both
are empty. Differences are in percentage points.

\paragraph{Pre-registration and statistics.} We fixed the data protocol before generating the test requests, and the
analysis plan before any system was scored on them \citep{vanmiltenburg2021prereg,recht2019imagenet,zhang2024gsm1k}.
Five tests were registered, with Holm correction over the five: the 9B distillation gain (H1), its interaction with
the rewrite layer (H2), and three tests of the place-expanded student (\S\ref{sec:absorb}), which is trained on queries that spell out every
place alternative: against the 27B student with the layer (H3a), and against the \emph{compact continuation}, a control
trained in the same way on the original compact queries, on the first fold (fold~0), raw (H3b) and with the layer (H3c). A test-set student score is the mean accuracy of its five fold checkpoints, each a complete planner that predicts every
request (not an ensemble).
Intervals are 95\,\% paired bootstrap intervals over requests (10,000 resamples); they describe request sampling, and
training-seed variation is reported separately. Further comparisons form a separate secondary family (Appendix
Table~\ref{tab:fresh}).

\paragraph{Label audit.} We audited the 152 request--record judgments that could lower the measured 9B gains (H1,
H2). An independent LLM review, blind to model predictions, resolved 137 and confirmed five reference corrections;
nine depend on a fact that the records do not state. Two domain experts judged the remaining six independently, agreeing on five and disagreeing on one
(Appendix~\ref{app:labelcheck}). Applying the agreed corrections  does not change system scores by more than 0.5 points or
alter any confirmatory conclusion.

\subsection{Rewrite layer}
\label{sec:layer}
A catalog can store the same fact in several places: a village may appear in a structured location field, in an
address or only in a text description. Between planner and executor we place a frozen, deterministic rewrite layer
with no learned component. It only \emph{adds} \emph{alternatives} to a query: further ways in which a condition can be met in this catalog,
joined to it by OR, to cover variation in fields, listing types, descriptions, amenities and spelling. For example, it searches a place name in every field that may hold it
and includes Studio listings in apartment requests. Some added alternatives need a \emph{guard}, a condition that
stops them from matching records outside the requested scope; for example, a description that mentions a village
counts only if the structured location in the record does not contradict it. Candidate alternatives come from catalog text
and from paraphrases generated by Sol, which also judged every candidate offline; every newly matched record was
checked in context. The rules were developed on the development requests (Appendix~\ref{app:layer-details}). They combine
field mappings for this schema with alternatives derived from the catalog. All
planners use the same layer version, and we report each result both on the original query of the planner (raw) and after applying the layer (+layer).
We call a query \emph{compact} if it states each condition once, leaving the alternatives to the layer, and
\emph{expanded} if it already spells them out.

\section{Distillation results}
\label{sec:supervision}
\begin{table}[t]
\centering\small
\setlength{\tabcolsep}{3pt}
\resizebox{\columnwidth}{!}{%
\begin{tabular}{@{}lrrrr@{}}
\toprule
 & \multicolumn{2}{c}{Exact \%} & \multicolumn{2}{c}{F1} \\
\cmidrule(lr){2-3}\cmidrule(l){4-5}
System & Raw & +layer & Raw & +layer \\
\midrule
9B base & 39.0 & 46.0 & 58.9 & 64.1 \\
9B student & 48.4 & 60.0 & 72.1 & 80.5 \\
9B SQL adapter & 33.2 & 39.2 & 51.6 & 56.7 \\
27B base & 48.2 & 61.5 & 71.3 & 79.4 \\
27B student & 54.3 & 66.0 & 80.7 & 86.8 \\
27B SQL adapter & 51.8 & 64.8 & 75.4 & 83.8 \\
Place-expanded & 53.5 & 64.5 & 80.4 & 88.1 \\
Compact cont.\ (fold 0) & 52.5 & 66.8 & 78.3 & 87.8 \\
Sol (API) & 54.8 & 69.2 & 82.2 & 90.2 \\
Kimi-K3 teacher (API) & 54.5 & 69.8 & -- & -- \\
GPT-OSS-120B (local) & 49.5 & 63.0 & 75.1 & 85.1 \\
\midrule
Registered test & \multicolumn{2}{r}{pts [95\,\%]} & \multicolumn{2}{r}{Holm $p$} \\
\midrule
H1 9B student $-$ base & \multicolumn{2}{r}{\ci{+9.4}{+6.0}{+12.8}} & \multicolumn{2}{r}{0.0005} \\
H2 9B student $\times$ layer & \multicolumn{2}{r}{\ci{+4.6}{+2.1}{+7.2}} & \multicolumn{2}{r}{0.0012} \\
H3a 27B $-$ expanded, +layer & \multicolumn{2}{r}{\ci{+1.4}{-0.7}{+3.6}} & \multicolumn{2}{r}{0.41} \\
H3b expanded $-$ compact & \multicolumn{2}{r}{\ci{-0.2}{-3.5}{+3.0}} & \multicolumn{2}{r}{1.00} \\
H3c expanded $-$ compact, +layer & \multicolumn{2}{r}{\ci{-3.5}{-6.5}{-0.8}} & \multicolumn{2}{r}{0.09} \\
\bottomrule
\end{tabular}}
\caption{Test-set exact accuracy, per-request F1 and the five registered tests; students are five-checkpoint
means. +layer F1 covers 398 requests (Appendix~\ref{app:f1}). H3b/H3c use the fold-0 checkpoints, as registered;
tests are raw unless marked +layer. Intervals are unadjusted, so H3c excludes zero while its Holm-adjusted $p$
does not pass. More comparisons: Appendix Table~\ref{tab:fresh}.}
\label{tab:fresh-main}
\end{table}

\paragraph{Distillation improves both planners.} On test requests the 9B student reaches 48.4\,\%, up from 39.0\,\%
for its base, a gain of $+9.4$ points $[+6.0,\,+12.8]$ (H1). The 27B student gains $+6.1$ $[+3.6,\,+8.7]$ over its base.
Per-request F1, which credits partially correct result sets, shows larger gains: the 9B student
rises from 58.9 to 72.1 and the 27B student from 71.3 to 80.7 (Appendix~\ref{app:f1}). Most of the 
improvement of the 27B student comes from ordinary distillation, which brings it to 52.4\,\% before the correction stage. The correction stage mainly
helps on requests whose correct result set is empty: on the 100 such test requests it beats a control that trains
the same 32 updates on original targets by $+3.8$ points $[+1.4,\,+7.0]$ (Appendix Table~\ref{tab:supervision}).

\paragraph{Public SQL transfers unevenly.} Training on public Spider SQL \citep{yu2018spider} instead of catalog queries (the SQL adapter) raises
the 27B base by 3.5 points but lowers the 9B base by 5.8. Distillation on catalog queries thus leads by 15.2 points at
9B, although the 9B SQL adapter had four times the updates, and by 2.6 at 27B (Appendix~\ref{app:supcfg}). On BIRD, the same recipe trained on its own SQL
adds $+1.24$ points $[-0.52,\,+3.06]$ to the 27B base (Appendix~\ref{app:bird}): training pays off
mainly where the base model does not already know the query language.

\paragraph{The rewrite layer adds to distillation.} The frozen layer improves exact accuracy by 6 to 15 points for
every system in Table~\ref{tab:fresh-main}, for most by more on test requests than on the development requests it
was built from (27B student: 11.7 against 9.0 points; Appendix Table~\ref{tab:q2}).

\paragraph{At 9B distillation and the layer are complementary.} The layer increases the advantage of the 9B student over
its base from 9.4 to 14.0 points, an interaction of $+4.6$ $[+2.1,\,+7.2]$ (H2). This is not simply the repair of
queries that fail to run: 3.80 of the 4.60 points arise on requests where the queries of both models execute
(Appendix~\ref{app:h2decomp}). Two additional seeds, run on different hardware, reproduce both effects (SD of the gain
across seeds 0.13 points; Appendix Table~\ref{tab:seeds}): across three seeds the gain is $+8.73$ $[+5.52,\,+12.07]$
and the interaction $+3.98$ $[+1.50,\,+6.58]$ (intervals resample requests and seeds). With the six audited label corrections
(\S\ref{sec:fresh}) they are $+8.65$ $[+5.30,\,+12.05]$ and $+5.10$ $[+2.60,\,+7.70]$ for the original seed. The interaction is smaller in F1 ($+3.0$ points) but remains positive (Appendix~\ref{app:f1}). At 27B the effects overlap
instead: the layer narrows the advantage of the student over its base from 6.1 to 4.5 points, so part of what the 27B
student learns the layer would have supplied anyway.

\section{What fails when the planner is trained on expanded queries?}
\label{sec:absorb}
If the rewritten queries provided by the layer are correct, a student trained on the rewritten queries might learn them and make the layer
unnecessary. We tested this for place-name search, the  largest component in the rewrite layer during development.

\paragraph{Design.}\label{sec:place} Starting from the 27B student, we trained for 64 more updates on its own training
rows, with every location predicate expanded to all fields that may hold the place, 
applying type and description templates of the layer, 
a guard wherever the catalog needs one, and each target re-verified to return exactly its
reference set. The compact continuation trains the same rows for the same 64 updates on the
original compact queries, so the two differ only in their targets; it was registered for fold~0, the expanded student for all folds (H3a--c).

\paragraph{The student adopts the expansion, but accuracy does not improve.} The place-expanded student writes the
expanded form in 255 of 400 test-set queries; the compact continuation never does. Yet raw accuracy does not change
($-0.2$ points $[-3.5,\,+3.0]$ on fold~0, H3b; $+0.2$ $[-2.0,\,+2.5]$ over five folds), and with the layer the
expanded student is 3.5 points lower (H3c; Table~\ref{tab:fresh-main}). Asking for the expanded form in the prompt makes it more frequent but not more accurate (Appendix Table~\ref{tab:place}).

\begin{figure}[t]
\centering
\fbox{\begin{minipage}{0.93\columnwidth}\small
\textbf{Request:} accommodation in place $x$. $S$: structured location matches $x$; $T$: text mentions $x$; $C$:
structured location contradicts $x$.\\[3pt]
\textbf{Expanded target:} $S \lor (T \land \neg C)$\quad \textbf{Student emits:} $S \lor T$\\
\textbf{Layer adds its guarded alternative:}\quad $S \lor T \lor (T \land \neg C)\;=\;S \lor T$\\[2pt]
A record that mentions $x$ but lies elsewhere still matches.
\end{minipage}}\\[4pt]
\includegraphics[width=\columnwidth]{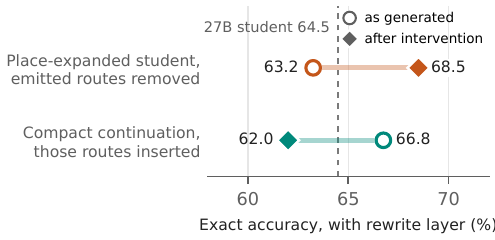}
\caption{\textbf{An additive rewrite cannot repair an unguarded expansion.} Top: schematic with one text field. Bottom: the edited fold-0 queries. Removing the expansions of the place-expanded student
recovers 19 of its 25 losses against the compact continuation; inserting those expansions into the compact
continuation causes the same 19 losses.}
\label{fig:route-guard}
\end{figure}

\paragraph{Expansions without guards defeat an additive layer.} In 199 of the 255 expanded queries, the place needs a
guard, as in the training targets. Only 72 of these queries include one (71 exactly as in the targets); the other 127
do not, and they include 20 of the 25 losses of the student against the compact continuation. An unguarded expansion
matches every record whose text mentions the place, including records located elsewhere. The layer cannot repair
this: it adds the correct, guarded alternative, but adding an alternative never removes a broader one
(Figure~\ref{fig:route-guard}). We tested this explanation by editing the queries of the two fold-0 checkpoints with a label-free rule that deletes the text-field alternatives of a place wherever a structured field already matches it. Removing the expansions of the student before applying the layer recovers 19 of its 25 losses against the compact
continuation and loses none of its 11 wins; with two further requests that also become correct, it rises from 253 to
274. Inserting the same expansions into the queries in the compact continuation causes exactly those 19 losses. Reweighting the loss does not fix this in a fold-0 development pilot: upweighting the guard tokens lowers guard use, and upweighting the token that opens a guard raises it (8 of 27 required guards) but suppresses needed place alternatives (Appendix~\ref{app:dn1}).

\paragraph{The problem is the interface, not expansion as such.} With its expansions removed, the expanded student
scores 68.45\,\% on test requests, above the 27B student with the layer (66.0\,\%) at all five checkpoints. It also
beats the compact continuation trained for the same number of updates (66.85\,\%). Instead of discarding expanded targets, one can thus reduce the queries to compact form before the layer:
whether a learned behavior helps depends on how it combines with the serving rules.

\section{Deployment trade-offs}
\label{sec:transfer}
\begin{table}[t]
\centering\small
\setlength{\tabcolsep}{2.5pt}
\begin{tabular}{@{}lrrrrr@{}}
\toprule
& & \multicolumn{3}{c}{27B student} & \\
\cmidrule(lr){3-5}
& 9B & 16-bit & 4-bit & ternary & Sol \\
\midrule
Exact, +layer (\%) & 60.0 & 66.0 & 66.0 & 66.9 & 69.2 \\
Exact, raw (\%) & 48.4 & 54.3 & 53.9 & 53.7 & 54.8 \\
Weights (GiB) & 17.7 & 51.2 & 15.7 & 6.9 & -- \\
Latency, 1 req.\ (s) & 3.3 & 10.9 & 4.4 & -- & 4.1 \\
GPU-s, vLLM, 16 req. & 0.31 & 1.18 & -- & -- & -- \\
GPU-s, llama.cpp, 1 req. & -- & -- & 4.62 & 2.31 & -- \\
API cost (USD/req.) & -- & -- & -- & -- & 0.0024 \\
\bottomrule
\end{tabular}
\caption{Serving on one NVIDIA GB10 workstation (Sol: API, with network); model time only. 16-bit models
under vLLM, 4-bit and ternary under llama.cpp (Appendix Tables~\ref{tab:cost}, \ref{tab:cost-detail},
\ref{tab:ternary}).}
\label{tab:deploy}
\end{table}

\paragraph{Accuracy and cost.} The 9B student needs 3.75$\times$ fewer GPU-seconds per request than the 16-bit
27B student, at a cost of 6 points with the layer, and loses 3.0 points raw and 4.9 with the layer when quantized to 4 bits
(Appendix~\ref{app:quant9b}). The 27B student is level with Sol ($-0.4$ points $[-2.7,\,+1.9]$) and ahead of GPT-OSS-120B ($+4.8$ $[+2.5,\,+7.3]$); with the layer, whose lexical variants Sol judged, Sol leads by 3.2 $[+1.3,\,+5.3]$.

\paragraph{Distillation on a ternary base preserves task accuracy.} The same recipe on Bonsai-2 27B
\citep{prismml2026bonsai} reaches 66.9\,\% with the layer from a 6.7\,GiB base plus a 0.2\,GiB adapter, level with
the 4-bit student ($-0.20$ points $[-1.45,\,+1.00]$ raw) and $+5.40$ $[+3.00,\,+7.75]$ above the untrained 16-bit
model it was converted from. The adapter is trained on a 16-bit copy of the ternary weights and used with the ternary file. In the same runtime it halves GPU-seconds per request and needs 9.6 instead of 17.6\,GiB of memory
(Appendix~\ref{app:ternary}).

\paragraph{Transfer varies by model and catalog.} On the catalogs of two other providers, the 27B student
is \ci{-13.8}{-20.0}{-7.6} points below its base on the larger one (200 requests), and \ci{-10.4}{-16.0}{-4.6} once a syntax error that the parser rejects is removed, so most of the loss is semantic. The 9B student gains \ci{+16.4}{+8.4}{+25.1} on the smaller one (110 requests). The rules of the layer read fields these catalogs lack, so a new catalog needs its own distillation data and a
port of the rules (Appendix~\ref{app:acl-moved}).

\section{Lessons for practitioners}
\label{sec:discussion}
\paragraph{Specify the planner--rule contract.} Checking a teacher query by execution shows that the
query is right as a whole, not that a student learns its interdependent parts together. Here the student learned
place alternatives without their guards, and a layer that only adds alternatives cannot remove one that is too broad.
Either keep the alternatives out of the planner output, so the rules
expand an atomic predicate, or normalize the query before rewriting it; and test the planner together with the rules.

\paragraph{Not every addition to the training data helps.} In development experiments, preference training on hard negatives (execution-checked wrong queries made by editing correct ones) never beat a supervised continuation with the same number of updates, and in a five-fold run on an earlier request pool it
lowered accuracy by 3.9--4.8 points. Adding targets written for a second, renamed schema of the same catalog left every
outcome on 61 held-out development requests unchanged, under both schemas. Targets with verified spelling variants produced
incomplete queries and repetition loops \citep{holtzman2020curious,welleck2020unlikelihood} (Appendices~\ref{app:levers}
and~\ref{app:lexical-details}). Here, effort was better spent on verified targets for
the catalog at hand.

\paragraph{Re-test on sealed requests.} Several development effects, including the expanded-target advantage, did not
survive the sealed test set, which an LLM pipeline with source-backed labels made practical to build.

\section{Related work}
\label{sec:related}
\textbf{Distillation for query generation.} Sequence-level distillation \citep{kim2016sequence} and verified
self-training \citep{zelikman2022star,singh2024restem} underlie our training. In text-to-SQL, execution-filtered
teacher or self-generated queries train smaller models
\citep{yang2024sense,pourreza2024dts,li2024codes,zhong2024kid,he2025starsql,zhang2025exesql,li2025omnisql}, and small
fine-tuned models already emit executable API or Elasticsearch queries \citep{daiber2025dispatchqa,xue2025textes}.
Text-to-SQL work mostly uses public, multi-database benchmarks
\citep{yu2018spider,li2023bird,zhong2020testsuite,stoisser2025struct}; we study one proprietary language and vary how much catalog-specific
behavior the training queries spell out. Output representation changes parsing
accuracy \citep{guo2019irnet,guo2020unimer,gan2021natsql,herzig2021unlocking}, and target complexity
must suit the student \citep{zhou2020understanding,li2025smallmodels}.
Unlike \textbf{schema-linking and repair} methods
\citep{lin2020bridge,li2023resdsql,pourreza2023dinsql,talaei2024chess,shen2025maple,lee2026gate}, our layer is
held fixed; we ask how it combines with distilled planners and whether its behavior can move into their targets \citep{yu2024system2}.

\section{Conclusion}
\label{sec:conclusion}
Distilling teacher queries gives small, self-hostable planners reproducible gains on sealed test requests, and the
27B student matches a frontier API model. Training targets and serving rules must be designed together: a student
trained on expanded targets learned the alternatives but not their guards, yet with its expansions deleted before the
rules it is the most accurate 27B student. Combined
with these rules, the 9B student answers 60.0\,\% of test requests exactly at about a quarter of the GPU
time used by the 27B student, and the ternary 27B student answers 66.9\,\% from 6.9\,GiB of weights, so both serve on a single workstation.

\section*{Limitations}
\label{sec:limitations}
\paragraph{Scope.} We study one commercial catalog and one proprietary query language. The distilled planner is
intended for product integration but has not yet been evaluated in production. Test requests are LLM-generated and
labels are LLM-adjudicated against the source records of the catalog, under the same policy and fact base as the
development set; neither is a sample of live traffic. Against 124 manually labeled control pairs, the development labels
agree on 114 and disagree on 2 (Appendix~\ref{app:controls}). Other catalogs need their own distillation data (\S\ref{sec:transfer}).

\paragraph{Selection and seeds.} The 321 development requests were reused for model and rule development, and the
27B student was the best of nine named configurations compared on them; a retrospective analysis estimates that this
selection inflates its development score by about 3--8 requests. The test set addresses this directly: the 27B student gains $+6.1$
points $[+3.6,\,+8.7]$ over its base, against $+5.3$ on development. The 9B recipe was retrained at three seeds (seed SD 0.13
points for the gain of H1 and 0.33 for the interaction); for the 27B student, a second seed of its final stage reproduced
its test-set contrasts ($+7.0$ against $+6.1$ points over the base), but full training was not repeated
(Appendix~\ref{app:seed}).

\paragraph{Design choices behind the labels.} Reference sets and training targets also depend on choices we did not
vary: the \dsl{} specification (for example, a negation must sit inside a conjunction with a positive condition,
because a standalone negation would return almost the whole catalog unranked), the catalog schema, how requests were
generated and labeled, the label policy that treats every stated preference as required, the planning system prompt,
the teacher and the training recipes. Other choices could change both the targets and the measured accuracies.

\paragraph{The rewrite layer.} The rules were designed after inspecting misses on the development requests. Sol
judged the lexical variants (and paraphrased some of them), so comparisons with Sol under the layer are not neutral.
Reconfigured only for new field names, the layer raises the 27B student from 54.2 to 64.8\,\% on a copy of the same
catalog with every field renamed; porting its catalog-specific rules to other catalogs is future work.

\paragraph{Controls.} The 9B and 27B students differ in more than size: they build on different Qwen releases (3.5
and 3.8), and the 27B student has four times the updates (256 against 64), translated training requests and a
correction stage. Neither the size comparison nor the public-SQL interaction therefore shows the effect of model size
alone; with the same number of updates, the 27B student still leads by 3.2 points. The mechanism of
\S\ref{sec:absorb} rests on query edits for one matched pair of fold-0 checkpoints (Appendix~\ref{app:q9}).

\paragraph{Timings.} Timings cover model serving only, mix vLLM and llama.cpp runtimes, and include network delay for
API models (Appendix~\ref{app:serving}).

\section*{Ethics and Data Statement}
\paragraph{Data and permissions.} The accommodation catalog and the development request texts are the proprietary data
of an accommodation-catalog provider, used under agreement for this research; they are not released. The records
describe accommodation properties, and the requests are LLM-generated or were written by a project team member
for evaluation; no user logs or personal data
are involved, which we checked by inspecting the record fields and the request sources. An anonymous supplement accompanies the manuscript with aggregate results, analysis artifacts and provenance. The
complete code, trained adapters, prompts, request texts and labels are retained in a private project archive;
no public code or model release is authorized. The experiment descriptions, configuration records and statistical
specification document the procedure; access to proprietary artifacts requires the owner's permission.
\paragraph{Licences and intended use.} Qwen3.8-27B and Qwen3.5-9B are released under Apache-2.0, GPT-OSS-120B under
Apache-2.0 and Kimi-K3 under its own licence; Spider is CC BY-SA 4.0; vLLM is Apache-2.0 and llama.cpp MIT. Teacher
outputs from Kimi-K3 and from the frontier API model Sol (which wrote the correction stage) were used to train a
task-specific student under the providers' terms. The work and the archived adapters are intended for research on
catalog search over this DSL (accommodation requests), not as general-purpose models.
\paragraph{Risks.} A deployed student returns wrong or incomplete result sets without warning (exact-set accuracy
48--66\,\% for the 9B and 27B students on the test set; per-request F1 72--87), which in a booking context can hide suitable accommodation or show unsuitable ones; the
rewrite layer, monitoring and a human-in-the-loop booking step are the mitigations we assume. Distilling from API
models depends on provider terms, and the compute is reported in Appendix~\ref{app:exposure}.
\paragraph{Human annotation.} No annotators were recruited and no crowd or paid annotation was collected; the labels
are LLM-adjudicated as described in \S\ref{sec:setup}. Two of the authors, as domain experts, judged the six
interpretation cases of the label audit. Two small label sets annotated earlier by one of the authors are used for
evaluation: 20 requests on a second provider's catalog (Appendix~\ref{app:transfer}) and the 124 control pairs of
Appendix~\ref{app:controls}.
\paragraph{AI assistance.} AI assistants were used for coding and writing support under the authors' direction. The authors designed the study, verified all results and take full
responsibility for the content.

\bibliography{refs-v2}
\clearpage
\appendix
% Appendix float placement: allow several wide tables per page so they stay near their text.
\setcounter{dbltopnumber}{4}\renewcommand{\dblfloatpagefraction}{0.5}\setcounter{topnumber}{4}
\section{Additional results and experimental details}
\label{app:acl-moved}
The anonymous supplement contains an extended appendix with the full experimental record. This shorter appendix
keeps the tables and details that the main text cites. Throughout, ``+layer'' is the full rewrite layer of
\S\ref{sec:layer} (called layer v3 in the tables); layer v2 is an earlier version without the syntax normalizer and
the verified spelling variants. The development set has 321 requests and the test set 400; development results are
in requests and test-set results in percentage points unless stated. Further terms: a \emph{fold-$k$ checkpoint} is
the student trained without fold~$k$ and scored on the held-out requests of that fold; \emph{rows} are training examples; an \emph{arm} is a trained variant under test
and its \emph{control} the matched comparison; RAW and raw both mean without the layer; \emph{empty-answer} requests have an
empty reference set; SFT-256 (supervised fine-tuning, 256 updates) is the 27B student before its correction
stage.
\begin{table*}[tp]
\centering\small
\setlength{\tabcolsep}{4pt}
\begin{minipage}[t]{0.44\textwidth}\vspace{0pt}\resizebox{\linewidth}{!}{%
\begin{tabular}{@{}lrr@{}}
\toprule
System (test set $N=400$) & Raw \% & +layer v3 \% \\
\midrule
9B base & 39.0 & 46.0 \\
9B student (5 checkpoints) & 48.4 & 60.0 \\
9B SQL adapter & 33.2 & 39.2 \\
27B base & 48.2 & 61.5 \\
27B SQL adapter & 51.8 & 64.8 \\
27B student (5 checkpoints) & 54.3 & 66.0 \\
place-expanded student (5 checkpoints) & 53.5 & 64.5 \\
compact continuation (fold 0) & 52.5 & 66.8 \\
Sol & 54.8 & 69.2 \\
GPT-OSS-120B & 49.5 & 63.0 \\
\multicolumn{3}{@{}l}{\emph{additional rows}} \\
SFT-256 (5 checkpoints) & 52.4 & 65.6 \\
27B student, correction stage re-run with seed 620 (5 checkpoints) & 55.2 & 66.4 \\
SFT-256, seed 620 (5 checkpoints) & 52.8 & 66.1 \\
correction control (5 checkpoints) & 52.6 & 65.4 \\
Kimi-K3 teacher, run as a planner like the API models & 54.5 & 69.8 \\
Terra & 53.0 & 67.5 \\
27B, 64 updates, seed 619 / 620 (5 checkpoints each) & 51.7 / 51.6 & 64.8 / 64.9 \\
\bottomrule
\end{tabular}}\end{minipage}\hfill
\begin{minipage}[t]{0.54\textwidth}\vspace{0pt}\resizebox{\linewidth}{!}{%
\begin{tabular}{@{}lrr@{}}
\toprule
Pre-registered test & Points [95\,\% CI] & Holm $p$ \\
\midrule
H1 9B student $-$ 9B base, RAW & \ci{+9.4}{+6.0}{+12.8} & 0.0005 \\
H2 9B layer interaction & \ci{+4.6}{+2.1}{+7.2} & 0.0012 \\
H3a 27B student $-$ place-exp., +layer & \ci{+1.4}{-0.7}{+3.6} & 0.41 \\
H3b place-exp.\ $-$ compact cont., fold 0, RAW & \ci{-0.2}{-3.5}{+3.0} & 1.00 \\
H3c place-exp.\ $-$ compact cont., fold 0, +layer & \ci{-3.5}{-6.5}{-0.8} & 0.09 \\
\midrule
Secondary family & Points [95\,\% CI] & Unadjusted $p$ \\
\midrule
E2a 27B student $-$ SFT-256, empty-answer, RAW & \ci{+2.2}{0.0}{+5.2} & 0.16 \\
E2b 27B student $-$ corr.\ control, empty-answer, RAW & \ci{+3.8}{+1.4}{+7.0} & 0.0038 \\
E3a 27B $-$ 9B student, both 64 updates, RAW & \ci{+3.2}{+1.3}{+5.3} & 0.0019 \\
E4a 27B student $-$ Kimi-K3 teacher, RAW & \ci{-0.2}{-2.35}{+2.05} & 0.89 \\
E9a place-exp.\ $-$ compact cont., five folds, RAW & \ci{+0.2}{-2.0}{+2.5} & 0.87 \\
\bottomrule
\end{tabular}}\end{minipage}
\caption{Complete test-set results: 400 sealed requests with source-backed LLM labels (construction in \S\ref{sec:fresh}; main-text summary in Table~\ref{tab:fresh-main}). H1 and
H2 pass the family-wise 0.05 threshold. Intervals are unadjusted 95\,\% intervals; H3b/H3c use fold~0, as
pre-registered (five folds: Appendix~\ref{app:q9}).
Checkpoint ranges (raw / +layer): 9B student 47.0--49.8 / 56.5--61.8; 27B student 54.0--54.8 / 63.8--69.0.
SFT-256 is the 27B student before its 32-update correction stage; the correction control applies the same 32 updates
to original-target rows; the 64-update 27B rows match the number of updates of the 9B student; Terra is a frontier API
model. E2a--E9a are secondary comparisons ($p$ unadjusted; after Holm
correction over these five tests only E2b, $p=0.015$, and E3a, $p=0.0095$, are significant). E2a/E2b use the 100
empty-answer requests (correct answer is the empty set).
}
\label{tab:fresh}
\end{table*}

\subsection{Per-request F1}
\label{app:f1}
Per-request F1 between the returned and reference record sets credits partially correct answers; it is 1 when both
sets are empty and 0 for a query that fails to parse or execute. It is computed from the same cached executions as
exact accuracy. +layer F1 uses the 398 requests whose rewritten
queries have cached executions. Intervals are paired request bootstraps (2,000 resamples), unadjusted.

\begin{table*}[tp]
\centering\small
\setlength{\tabcolsep}{6pt}
\begin{tabular}{@{}lrr@{}}
\toprule
Contrast (test set) & exact, pts & F1, pts \\
\midrule
9B student $-$ base, raw & $+9.40$ $[+6.10,\,+12.90]$ & $+13.18$ $[+9.58,\,+16.85]$ \\
9B interaction (398) & $+4.42$ $[+1.86,\,+6.98]$ & $+2.98$ $[+1.17,\,+4.87]$ \\
27B student $-$ base, raw & $+6.05$ $[+3.60,\,+8.65]$ & $+9.34$ $[+6.50,\,+12.20]$ \\
27B student $-$ Sol, raw & $-0.45$ $[-2.65,\,+1.80]$ & $-1.52$ $[-3.58,\,+0.69]$ \\
27B student $-$ Sol, +layer (398) & $-3.27$ $[-5.18,\,-1.26]$ & $-3.45$ $[-5.26,\,-1.66]$ \\
\bottomrule
\end{tabular}
\caption{Exact and F1 contrasts on the test set. The exact column recomputes the exact-match contrasts with this
bootstrap (+layer rows on the 398 covered requests), so it differs slightly from Tables~\ref{tab:fresh}
and~\ref{tab:claims}, which use all 400 requests.
On nonempty requests, the raw precision and recall of the 27B student are 85.5 and 76.0 (89.3 and 90.4 with the layer).}
\label{tab:f1}
\end{table*}

\begin{table*}[tp]
\centering\small
\setlength{\tabcolsep}{3pt}
\resizebox{\textwidth}{!}{%
\begin{tabular}{@{}llll@{}}
\toprule
claim & development (321; requests, pts) & test set (400; pts) & status on test set \\
\midrule
H1 9B student $-$ 9B base, raw & \ci{+40}{+27}{+55} (12.5) & \ci{+9.4}{+6.0}{+12.8} & confirmatory, supported \\
27B student $-$ 27B base, raw / +layer & \ci{+17}{+7}{+28} / \ci{+11}{0}{+22} & \ci{+6.1}{+3.6}{+8.7} / \ci{+4.5}{+1.6}{+7.5} & secondary \\
27B student $-$ GPT-OSS-120B, raw / +layer & \ci{+12}{+1}{+23} / \ci{+8}{-2}{+18} & \ci{+4.8}{+2.5}{+7.3} / \ci{+3.0}{+0.1}{+6.0} & secondary \\
27B student $-$ Sol, raw & \ci{+9}{-1}{+21} & \ci{-0.4}{-2.7}{+1.9} & secondary \\
27B student $-$ Sol, +layer & \ci{+1}{-10}{+12} (0.3) & \ci{-3.2}{-5.3}{-1.3} & secondary \\
SQL adapter $-$ base, 9B / 27B, raw & $-5$ / $+3$ ($-1.6$ / 0.9) & \ci{-5.8}{-9.5}{-2.0} / \ci{+3.5}{+1.5}{+5.8} & secondary \\
distilled $-$ SQL adapter, 9B / 27B, raw & \ci{+45}{+30}{+60} / \ci{+15}{+5}{+26} & \ci{+15.2}{+11.7}{+18.8} / \ci{+2.6}{+0.8}{+4.5} & exploratory \\
difference 9B $-$ 27B, raw / +layer & \ci{+30}{+11}{+48} / \ci{+46}{+26}{+67} & \ci{+12.6}{+8.5}{+16.7} / \ci{+19.5}{+14.9}{+24.3} & exploratory \\
H2 9B layer interaction (v3) & $+16$ (5.0) & \ci{+4.6}{+2.1}{+7.2} & confirmatory, supported \\
layer gain (v3 $-$ raw), per system & $+19$ to $+38$ (5.9 to 11.8) & $+6.0$ to $+14.5$ & secondary \\
H3a 27B student $-$ place-expanded student, +layer & \ci{+16}{+5}{+28} (5.0) & \ci{+1.4}{-0.7}{+3.6} & confirmatory, not supported \\
H3b place-expanded $-$ compact continuation, fold 0, raw & \ci{+7}{0}{+15} (11.5) & \ci{-0.2}{-3.5}{+3.0} & confirmatory, not supported \\
H3c place-expanded $-$ compact continuation, fold 0, +layer & \ci{-1}{-4}{+2} ($-1.6$) & \ci{-3.5}{-6.5}{-0.8} & confirmatory, not supported (Holm $p=0.09$) \\
\bottomrule
\end{tabular}}
\caption{Development and test-set evidence for each claim. Development column: differences in requests on the 321
development requests, with points in parentheses and family-clustered intervals; +layer is layer v3, and the 9B base
scores 149 after re-execution (Appendix~\ref{app:executor}); the layer-gain row covers the systems also scored on the
test set. Test-set column: points on the 400 sealed requests with 95\,\% request-bootstrap intervals; the two sets are
never pooled. Confirmatory: pre-registered, Holm over H1--H3c. Secondary: pre-specified, reported with intervals. Accuracy levels
are not comparable across the two sets.
}
\label{tab:claims}
\end{table*}

\begin{table}[htbp]\centering\small\setlength{\tabcolsep}{3pt}
\resizebox{\columnwidth}{!}{%
\begin{tabular}{@{}llrrr@{}}\toprule
Model & Supervision & RAW & +v2 & +v3 \\\midrule
9B & Base & 149 (46.4\%) & 164 (51.1\%) & 170 \\
9B & Public SQL & 144 (44.9\%) & 163 (50.8\%) & 174 \\
9B & Distilled DSL & 189 (58.9\%) & 214 (66.7\%) & 226 \\
27B & Base & 191 (59.5\%) & 217 (67.6\%) & 226 \\
27B & Public SQL & 194 (60.4\%) & 221 (68.8\%) & 232 \\
27B & SFT-256 & 201 (62.6\%) & 225 (70.1\%) & 234 \\
27B & 27B student & 208 (64.8\%) & 230 (71.7\%) & 237 \\
27B & 27B student, correction stage seed 620 & 204 (63.6\%) & 226 (70.4\%) & 233 \\
\bottomrule\end{tabular}}
\caption{Exact count and percentage on the 321 development requests (test-set confirmation: Table~\ref{tab:fresh}).
SFT-256 is the 27B student before its correction stage; the seed-620 row re-runs only that stage. The +v2 and +v3
columns apply layers v2 and v3 to the same queries. The 9B base row uses the current executor (Appendix~\ref{app:executor}). On development the 27B student gains \ci{+17}{+7}{+28} over its base and the 9B student
\ci{+40}{+27}{+55}; full paired contrasts are in the extended appendix (Supplement).}
\label{tab:supervision}\end{table}

\begin{table*}[tp]
\centering\small
\setlength{\tabcolsep}{3pt}
\resizebox{\textwidth}{!}{%
\begin{tabular}{@{}lrrlrrl@{}}
\toprule
& \multicolumn{3}{c}{27B student} & \multicolumn{3}{c}{Sol} \\
\cmidrule(lr){2-4}\cmidrule(l){5-7}
component (added to) & 321, req. & test, req. & test, pts [95\,\%] & 321, req. & test, req. & test, pts [95\,\%] \\
\midrule
P, place (raw query) & $+14$ & $+6.4$ & \ci{+1.6}{-0.2}{+3.5} & $+13$ & $+6.0$ & \ci{+1.5}{-0.2}{+3.5} \\
A, amenity (raw + P) & $-1$ & $+18.4$ & \ci{+4.6}{+2.7}{+6.8} & $+5$ & $+23.0$ & \ci{+5.8}{+3.2}{+8.5} \\
A2 guards (instead of A, raw + P) & $+5$ & $+0.4$ & -- & $+3$ & $0$ & -- \\
T1+T2 (raw + P) & $+4$ & $+6.2$ & \ci{+1.6}{+0.6}{+2.8} & $+4$ & $+8.0$ & \ci{+2.0}{+0.8}{+3.5} \\
L, lexical (layer v2) & $+7$ & $+15.8$ & \ci{+4.0}{+1.9}{+6.1} & $+12$ & $+19.0$ & \ci{+4.8}{+2.8}{+6.8} \\
\bottomrule
\end{tabular}}
\caption{Gain from adding each layer component to the query in parentheses: on the 321 development requests (in
requests) and on the 400 test requests (in requests, and in points with a 95\,\% request-bootstrap interval). The 27B
student is the five-checkpoint mean, so test-set request counts can be fractional. Components are defined in
Appendix~\ref{app:layer-details}. The decomposition for all ten test-set systems is in the extended appendix
(Supplement).
}
\label{tab:q2}
\end{table*}

\begin{table*}[tp]
\centering\small
\resizebox{\textwidth}{!}{%
\begin{tabular}{@{}llrlccr@{}}
\toprule
model (all continue the 27B student for 64 updates) & requests & raw & difference (gains/losses) & uptake & parse failures & +v2 / +v3 \\
\midrule
27B student (reference) & fold 0 (61) & 35 & -- & 0\,\% & 0 & 43 / 45 \\
compact continuation: same rows, original targets & fold 0 (61) & 33 & -- & 0\,\% & 0 & 41 / 44 \\
place-expanded: same rows, place-expanded targets & fold 0 (61) & 40 & arm$-$control \ci{+7}{0}{+15} (9/2) & 48\,\% (27/56) & 1 & 41 / 43 \\
compact continuation, seed 620 (same 61 requests) & fold 0 (61) & 35 & -- & 0\,\% & 0 & 43 / 45 \\
place-expanded, seed 620 (same 61 requests) & fold 0 (61) & 42 & arm$-$control $+7$ (8/1) & 48\,\% (27/56) & 0 & 42 / 44 \\
\multicolumn{3}{@{}l}{fold 0, arm $-$ control with layer v3 (seed 619 / 620)} & \ci{-1}{-4}{+2} / \ci{-1}{-3}{0} & & & \\
\midrule
place-expanded, five folds & 321 & 202 & arm$-$27B student \ci{-6}{-20}{+8} (17/23); arm$-$SFT-256 \ci{+1}{-12}{+15} & 43\,\% (123/287) & 5 & 209 / 221 \\
27B student, five folds & 321 & 208 & -- & 0\,\% & 0 & 230 / 237 \\
\multicolumn{3}{@{}l}{with layer, five folds} & arm$-$27B student: v2 \ci{-21}{-32}{-10}; v3 \ci{-16}{-28}{-5} & & & \\
\midrule
aligned prompt: 27B student & 321 & 203 & vs original prompt \ci{-5}{-19}{+9} & 36\,\% (103/287) & 3 & -- \\
aligned prompt: place-expanded, folds 0--3 & 258 & 162 & vs original prompt \ci{+3}{-7}{+12} & 50\,\% (115/229) & 5 & -- \\
\bottomrule
\end{tabular}}
\caption{Place-expanded stage on development (\S\ref{sec:absorb}). Arm: place-expanded student; control: compact
continuation. Uptake: share of held-out queries with a place condition that use the expanded form. Gains/losses: requests only the arm, or only the control, answers exactly. Raw exact per fold, arm/27B student/SFT-256: 40/35/34, 43/46/45, 34/41/36, 42/43/42, 43/43/44. Folds 1--4 have a per-fold compact
continuation (Appendix~\ref{app:q9}); test-set tests are in Table~\ref{tab:fresh}. The seed-620 pair repeats the fold-0 arm and control from the same checkpoint
and rows with another training seed. Aligned prompt: the system-prompt line
that describes the compact place form is replaced by the expanded form; this raises uptake (27B student from 0 to
36\,\%, place-expanded student from 43 to 50\,\%) but not exactness; arm aligned $-$ 27B student aligned \ci{-1}{-11}{+9}.
}
\label{tab:place}
\end{table*}

\begin{table*}[tp]\centering\small\setlength{\tabcolsep}{3pt}
\resizebox{\textwidth}{!}{%
\begin{tabular}{@{}lrr@{}}\toprule
\multicolumn{3}{@{}l}{\textbf{A. Size comparison: BF16, vLLM}}\\
 & 9B student & 27B student \\\midrule
RAW exact /321 & 189 & 208 \\
+layer v3 exact /321 & 226 & 237 \\
Weights (GiB) & 17.72 & 51.23 \\
Model latency p50 (s), concurrency 1 & 3.28 & 10.86 \\
GPU-s/query, concurrency 16 & 0.31 & 1.18 \\
\bottomrule\end{tabular}\quad
\begin{tabular}{@{}lrr@{}}\toprule
\multicolumn{3}{@{}l}{\textbf{B. Quantization: 27B, llama.cpp, fold 0}}\\
 & F16 & Q4\_K\_M \\\midrule
Weights (GiB) & 50.91 & 15.66 \\
Model latency p50 (s), concurrency 1 & 10.5 & 4.4 \\
\bottomrule\end{tabular}\quad
\begin{tabular}{@{}lrrr@{}}\toprule
\multicolumn{4}{@{}l}{\textbf{C. Common runtime: llama.cpp, fold 0, GPU-s/query}}\\
 & conc.\ 1 & conc.\ 4 & GiB \\\midrule
9B student, F16 & 3.18 & 1.36 & 16.3 \\
9B student, Q4\_K\_M$^{*}$ & 1.20 & 0.61 & 6.2 \\
27B student, Q4\_K\_M & 4.67 & 2.11 & 17.6 \\
27B student, F16 & 11.19 & 4.75 & 50.7 \\
\bottomrule\end{tabular}}
\caption{Deployment comparisons on one NVIDIA GB10 workstation (128\,GB unified memory); development requests.
BF16/F16: 16-bit weights; Q4\_K\_M: llama.cpp 4-bit format. Across five folds, Q4 scores 205 RAW versus 208 for the
vLLM BF16 reference ($-3\,[-8,+2]$, two gains and five losses). Timings exclude the rewrite layer (on CPU) and database execution.
Panel C puts all four configurations on one runtime (llama.cpp fork 3b19c377, same 64 prompts, one server at a time, memory measured once the server is ready),
where the 16-bit 27B/9B ratio is 3.52 (concurrency 1) and 3.49 (concurrency 4). $^{*}$The 4-bit 9B loses 9 of 321 development
requests \ci{}{-18}{-1} (Appendix~\ref{app:quant9b}). Full conditions and API
costs: Table~\ref{tab:cost-detail}.}
\label{tab:cost}\end{table*}

\subsection{Cross-catalog transfer}
\label{app:transfer}
Two catalogs from other providers were used during development for error analysis: catalog A (110 requests) and catalog B (200 requests). All transfer results are raw, with the shared prompt and students as
means of their five fold checkpoints; intervals resample request families of each catalog.

\paragraph{27B student.} On catalog B the 27B student is \ci{-27.6}{-40.0}{-15.2} below the untrained base. Between 7
and 44 of its queries per fold fail to parse, against 22 for the base. The
 parser normalizer of the layer, which removes \texttt{boolean\_and}/\texttt{boolean\_or} wrappers with a single argument
that the grammar rejects, lifts the 27B student from 140.4 to 150.2 when applied to both sides and cuts its parse
failures from 20.0 to 8.4 per fold, with 0 correct answers broken. The gap narrows to \ci{-20.8}{-32.0}{-9.2}: syntax explains about a quarter of the
catalog-B loss, and the rest comes from wrong conditions. The base model wraps its catalog-A queries in Markdown triple backticks (\texttt{\textasciigrave\textasciigrave\textasciigrave}), which the parser rejects. On catalog A, the raw lead of
\ci{+9.0}{-0.4}{+19.2} of the 27B student becomes \ci{-2.0}{-10.3}{+7.3} once the Markdown backticks of the base are stripped, and
\ci{+4.4}{-4.1}{+13.5} with the normalizer on both sides.

\paragraph{9B student.} The 9B student scores 87.0 on catalog A against 69 for the untrained 9B,
\ci{+18.0}{+9.2}{+27.6}, and \ci{+18.2}{+9.3}{+27.8} with the normalizer on both sides. The 9B base adds no backticks; parse failures fall from 13 (base) to 4.8 per fold (student). On catalog B
it is level with its base: 105.2 against 104, \ci{+1.2}{-11.4}{+13.2}.

\paragraph{Reserved sets and the layer.} Two reserved sets, held back from all development, were scored exactly once (20
requests on catalog A; 70 on a copy of the main catalog with every field renamed). The 27B student is \ci{+0.4}{-1.8}{+3.0} against the base on the first once
the backticks of the base are stripped, and \ci{-1.0}{-3.6}{+0.4} on the second. The layer without its normalizer rewrote 0
queries on either set, because neither catalog has a field the layer reads.

\section{Additional interventions}
\label{app:levers}
Each row names what was changed, what it measured and on which requests; pp = percentage points of that set.
Rows marked ``earlier labels'' were scored on all 457 development requests under an earlier labeling, or on an
earlier 165-request subset; they predate the verified benchmark and are not directly comparable with the 321-request
numbers of the main text. Uptake is the share of queries that use the form the targets teach.

\begin{table*}[tp]
\centering\footnotesize
\setlength{\tabcolsep}{3pt}\renewcommand{\arraystretch}{0.9}
\begin{tabular}{@{}>{\raggedright\arraybackslash}p{2.3cm}>{\raggedright\arraybackslash}p{4.4cm}>{\raggedright\arraybackslash}p{6.05cm}>{\raggedright\arraybackslash}p{2.6cm}@{}}
\toprule
change & what was tried & result & requests \\
\midrule
More exposure & 440 training examples in the teacher's style & 24.9\,\% of queries (114/457) take up the style, against 87--90\,\% for other target sets at 256 updates; vs control $-0.66$\,pp $[-3.57,\,+2.20]$ & 457, earlier labels \\
Adapter rank & LoRA rank 8 $\to$ 64, same targets & $+0.44$\,pp $[-1.53,\,+2.33]$; uptake unchanged & 457, earlier labels \\
Whole-query imitation & distil queries of a frontier model whose prompt asks for defensive, fully specified queries & 277 vs 274 exact, $+0.66$\,pp $[-2.02,\,+3.31]$; the student takes up the style in 5.5\,\% of queries, the teacher uses it in 80\,\% & 457, earlier labels \\
Distilling the layer & train on the queries produced by the rewrite layer & share of queries that parse falls from 0.996 to 0.729 / 0.764 (two seeds) & 457, earlier labels \\
Self-training & fine-tune on the exactly correct queries the student sampled itself (391 rows); repeated rounds (expert iteration) & $-1.21$\,pp $[-3.33,\,0.00]$ vs the weight-averaged model; further rounds solve no new requests & 165, earlier labels \\
GRPO & reinforcement learning rewarded by execution, 40 of 150 planned steps & greedy outputs identical to the starting model at steps 10--40, $\Delta$ 0.00 [0,\,0] & 165, earlier labels \\
Hard negatives (DPO) & DPO on 276 execution-checked wrong queries (AND/OR swaps, dropped conditions, wrong fields, flipped comparisons of 104 correct training queries), added to 32 supervised updates; control: the same 32 updates without negatives & 32 vs 33 of 86 exact, $-1.2$\,pp $[-7.7,\,+4.9]$; in the five-fold run on all 457 requests, DPO $-4.81$\,pp $[-7.27,\,-2.54]$ and ORPO $-3.94$\,pp $[-6.88,\,-1.11]$ vs the supervised checkpoints they started from & 86-request early screen; 457, earlier labels \\
Retrieved facts & about 8 retrieved groups of catalog terms ($\approx$130 tokens) added to each request, at inference and in training & at inference only: $-3$ requests on every label set; also trained, five folds: 277 vs 280, $-0.66$\,pp $[-1.78,\,+0.44]$ & 165 and 457, earlier labels \\
Facts in weights & first train on 6,351 catalog facts read from the index, then on queries & fact-recall test 0.04 $\to$ 0.34; vs control trained on raw catalog text $+0.00$\,pp $[-3.26,\,+3.26]$, vs control with equal compute $-1.09$\,pp $[-5.00,\,+2.44]$ & fold 0 (92), earlier labels \\
Evidence cards & a 174-token summary of the catalog wording relevant to the request & contains the missing wording for 7 of the 23 misses (with the layer) that need it (earlier card: 4); not trained & 99 layered misses \\
Fully expanded targets & targets with every alternative written out by a compiler, 256 updates & 203/321, \ci{+12}{-2}{+26} vs base; 18 queries fail to parse & 321 \\
Start from SQL & start from the Spider SQL adapter, then train on catalog targets plus translations, 256 updates & 201 raw; vs 27B student \ci{-7}{-22}{+9}, vs base \ci{+10}{-6}{+26}; 214 with the layer & 321 \\
Re-checked targets & same requests and updates, targets re-checked against the current labels & 199 vs 201 for SFT-256 (seed 620: 194 vs 200) & 321 \\
Second schema & 64 more updates of the 27B student (fold 0) on 146 requests with Sol-written targets under the original and a renamed schema (128+128 examples seen) vs 256 original-schema examples seen & identical outcomes on all 61 held-out requests under both schemas, raw and with the layer (0 fixed, 0 broken) & fold 0 (61) \\
More targets & additional verified targets plus corrected targets & fold 0: 34 of 61, as the control; fold 1: 44 vs 45 of 74 & folds 0--1 \\
Building corrections & three rounds in which a teacher rewrote failed targets after seeing the records its query returned & 16 passing targets from 146 requests (all already solved); 35 from 130 (trained as the correction stage); 28 from 94 misses (not trained) & -- \\
SQL-to-\dsl{} curriculum & 9B started from the public-SQL adapter, then trained on catalog queries & fold 0: 34 vs 33 of 61 when started from the untrained model & fold 0 (61) \\
Choosing among samples & pick one of 8 sampled queries by majority vote, by features of their results, or with a model that reads them & $+2$ to $+4$, every interval containing zero; reading model \ci{-1}{-10}{+8}; always picking the right one, if any (upper bound) \ci{+20}{+12}{+29} & 321 \\
Self-review & a second call reviews the query, without and with its results & 202 / 203 vs 205: $-0.93$\,pp $[-2.37,\,+0.31]$, $-0.62$\,pp $[-1.96,\,+0.61]$ & 321 \\
Ternary 27B, untrained & ternary build of the same base family & 167/321, \ci{-24}{-36}{-13} vs the 16-bit base; distillation recovers the loss (Appendix~\ref{app:ternary}) & 321 \\
Reworded absence targets & ``no X'' targets reworded to ``without X'' (2 of 21 rows) & same as the 27B student on empty-answer requests; raw 36 vs 35 & fold 0 (61) \\
\bottomrule
\end{tabular}
\caption{Additional interventions (shortened; full rows in the extended appendix, Supplement). The aligned prompt, the first spelling-variant pilot and the loss-reweighting arms are in Table~\ref{tab:place} and Appendices~\ref{app:layer-details} and~\ref{app:dn1}.}
\label{tab:levers}
\end{table*}

\section{Benchmark and statistics}
\label{app:bench}
The pre-registration and the supplement call the sealed test set the \emph{fresh} set and its requests
\emph{fresh requests}; file names keep that term. The supplement records the seal time of the test set (28 September 2026) with SHA-256 hashes of the protocol, the freeze records and the labels (\src{results/fresh/S77/seal-summary.json}).
\paragraph{Intervals.} Development intervals (321 requests) are paired family-clustered percentile bootstraps over the
249 request families (2,000 resamples, seed 619), in requests. Test-set intervals are paired request bootstraps (10,000
resamples, seed 619), in points unless stated; registered test-set tests use a two-sided paired sign-flip randomization
test (10,000 draws) with Holm correction. Some test-set analyses report differences in requests (of 400) with the
development bootstrap, treating each test request as its own family.

\subsection{Inference settings}\label{app:inference}
All systems receive the same system prompt and one request per call, and produce one sample. Table~\ref{tab:inference}
lists the decoding settings.
\begin{table}[htbp]\centering\small\setlength{\tabcolsep}{3pt}
\resizebox{\columnwidth}{!}{%
\begin{tabular}{@{}llll@{}}\toprule
systems & serving & decoding & output limit \\\midrule
Qwen bases, students, SQL adapters & vLLM, bf16, LoRA & greedy, seed 619, no thinking & 1,536 tokens \\
4-bit and ternary 27B students & llama.cpp & greedy, seed 619, no thinking & 1,536 tokens \\
GPT-OSS-120B & Ollama, MXFP4, GB10 & $T=0$, seed 619, reasoning medium & 4,096 tokens \\
Sol, Terra, Kimi-K3 & OpenRouter API & $T=0$, seed 619, reasoning medium & 1,200 tokens \\
\bottomrule\end{tabular}}
\caption{Inference settings. API model identifiers: \texttt{openai/gpt-5.6-sol}, \texttt{openai/gpt-5.6-terra},
\texttt{moonshotai/kimi-k3}.}
\label{tab:inference}\end{table}

\subsection{Worked example}\label{app:example}
One development request (Figure~\ref{fig:example}), as the 27B student (fold~0 checkpoint, which held the request out) and the frozen layer handle
it. Request: ``Are there any chalets in M\'eribel Village with 2 bathrooms?'' The reference set has 11 records.
\begin{figure*}[tp]
\begin{small}
\begin{verbatim}
raw query (27B student)
  boolean_and(filter(building_type == "Chalet"),
              match_phrase(sub_resort, "Méribel Village"),
              filter(bathrooms >= 2))
  -> 10 records; precision 1.0, recall 10/11; not exact

layered query (only the place component changes it)
  boolean_and(filter(building_type == "Chalet"),
              boolean_or(match_phrase(sub_resort,  "Méribel Village"),
                         match_phrase(address,     "Méribel Village"),
                         match_phrase(name,        "Méribel Village"),
                         match_phrase(description, "Méribel Village")),
              filter(bathrooms >= 2))
  -> 11 records = reference set; exact
\end{verbatim}
\end{small}
\caption{Worked example (one development request): raw 27B-student query, layered query and executed result sets.}
\label{fig:example}
\end{figure*}
The missed record, ``Modern compact chalet for six'' (a chalet with two bathrooms), has an empty \texttt{sub\_resort}
field and names M\'eribel Village only in its address, so the  single-field place predicate of the student cannot reach it.
The place component searches the place name in the four fields that can hold it; the other two conjuncts are untouched.
On the 321, the layer moves 36 of the 27B student requests from wrong to exact (net $+29$ with its breaks, 208 to
237; Table~\ref{tab:supervision}).

\subsection{Training seeds}
\label{app:seed}
In a pre-registered seed experiment the 9B student recipe was retrained at seeds 620 and 621, five folds each, on
an H100 rather than the GB10 that trained seed 619; the seed-619 adapters were re-scored on the H100 (193.4 of
400 against 193.6 on the GB10; the 9B base scores 159 there against 156). Table~\ref{tab:seeds} lists each seed. Seed
variation (SD 0.13 points) is small against request sampling (half-width about 3.3 points). The only other model fully retrained with a second seed is SFT-256 (seed 620 minus 619:
$+0.4$ points $[-0.1,\,+0.9]$ raw on the test set; $-1$ request on the 321). The 27B student seed-620 twin re-seeds
only its 32-update correction stage: it is $+0.9$ $[+0.1,\,+1.7]$ above the seed-619 student raw and $+7.0$
$[+4.3,\,+9.7]$ over the 27B base ($+6.0$ at seed 619).

\begin{table*}[tp]
\centering\small
\setlength{\tabcolsep}{3pt}
\resizebox{\textwidth}{!}{%
\begin{tabular}{@{}llccccc@{}}
\toprule
seed & trained on / scored on & student raw (of 400) & gain raw & gain +layer & interaction & 321 raw \\
\midrule
619 (main text) & GB10 / GB10 (base 156) & 193.6 & \ci{+9.4}{+6.0}{+12.8} & -- & \ci{+4.6}{+2.1}{+7.2} & 189 \\
619 re-scored & GB10 / H100 (base 159) & 193.4 & \ci{+8.6}{+5.3}{+12.0} & \ci{+12.75}{+8.70}{+16.75} & \ci{+4.15}{+1.55}{+6.85} & 189 \\
620 & H100 / H100 & 194.4 & \ci{+8.85}{+5.5}{+12.25} & \ci{+13.05}{+9.1}{+16.95} & \ci{+4.2}{+1.85}{+6.7} & 185 \\
621 & H100 / H100 & 194.0 & \ci{+8.75}{+5.6}{+12.0} & \ci{+12.35}{+8.55}{+16.2} & \ci{+3.6}{+1.15}{+6.2} & 185 \\
\midrule
three seeds (619 re-scored, 620, 621) & & & $+8.73$ $[+5.52,\,+12.07]$ & $+12.72$ $[+8.92,\,+16.58]$ & $+3.98$ $[+1.50,\,+6.58]$ & \\
\quad seed SD & & & 0.13 & 0.35 & 0.33 & \\
\bottomrule
\end{tabular}}
\caption{9B student recipe across training seeds (pre-registered). Test-set gains in points against the 9B
base run on the same host; per-seed intervals are request bootstraps, the three-seed interval a two-way bootstrap
over requests and seeds. Seeds 620 and 621 were trained on different hardware from seed 619.}
\label{tab:seeds}
\end{table*}

\subsection{Test-set label validation}\label{app:labelcheck}
\paragraph{Targeted source audit of the 9B results.} A paired contrast can change only where the result sets of the two
systems differ. We therefore took every predicted result set of the two 9B models for which a wrong label could have lowered H1 or
H2 (244 sets), collected the 152 request--record labels that decide them, and reviewed each against the full catalog
records and the annotation policy, without showing model predictions. An LLM source review resolved 137 decisions from the evidence, found nine that depend
on a fact the records do not state, and left six interpretation questions for domain experts; a second LLM review confirmed five
reference corrections. Two experts then judged the six cases independently, with the original records. They agreed
on five, four of which confirm the sealed label and one of which corrects it; the case on which the expert reviewers
disagreed stays unresolved. With the six confirmed
corrections applied equally to every system, the seed-619 five-checkpoint contrasts become $+8.65$ points
$[5.30,\,12.05]$ for H1 and $+5.10$ $[2.60,\,7.70]$ for H2 (unadjusted paired request bootstrap). Re-scoring every
test-set system under the six corrections moves each score by at most 0.5 points and changes none of the five confirmatory
conclusions; on the 100 registered empty-answer requests, the lead of the 27B student over its pre-correction-stage
checkpoint becomes significant after Holm correction ($+2.8$ points $[0.6,\,5.8]$, $p=0.049$).

\paragraph{Automated checks and coverage.} The frozen evaluator of the labeler re-derives every sealed label (0
mismatches). Substituting every alternative fact extraction changes exactly one sealed label, the label the experts
corrected above; it moves H1 by $-0.05$ points and the 27B student by $+0.25$. Of 988 labeled
candidates, 658 were resolved; the other 330 were excluded, mainly for conflicting source values (223) and for
requests that ask for a ski room, ski locker or boot room where the record mentions only a related facility, such as
unspecified ski storage, which the label policy cannot decide (62).

\subsection{Manual control pairs for the development labels}\label{app:controls}
To check the development labels against human judgment, we built 124 request--accommodation pairs from 33 manually
annotated requests with exact answers: up to two relevant accommodations per request, drawn at random, and the two
nonrelevant accommodations that share the most words with the request, as hard cases. Each pair takes its label from
the annotated result set. The development labels agree with 114 pairs, disagree with 2 and leave 8 unresolved.

\subsection{Supervision source by configuration}\label{app:supcfg}
The contrast is the difference-in-differences $(\text{9B student}-\text{9B public SQL})-(\text{27B student}-\text{27B public
SQL})$, paired per request and bootstrapped as one statistic. The ``both execute'' row is the part of it that arises on requests where both raw queries
execute, as in
Appendix~\ref{app:h2decomp}. Most of the raw test-set difference is the SQL adapter hurting the 9B ($-5.8$) while helping the 27B
($+3.5$). The 9B SQL adapter had four times the 9B student updates, which favors the SQL side; the two sizes also differ in
model generation, and the 27B student adds a correction stage (the SFT-256 rows remove it).
\begin{table*}[tp]
\centering\small
\setlength{\tabcolsep}{3pt}
\resizebox{\textwidth}{!}{%
\begin{tabular}{@{}lcccc@{}}
\toprule
contrast & test set raw, pts & test set +layer, pts & 321 raw, req. & 321 +layer, req. \\
\midrule
9B student $-$ 9B public SQL & \ci{+15.2}{+11.7}{+18.8} & \ci{+20.8}{+16.9}{+24.8} & \ci{+45}{+30}{+60} & \ci{+52}{+36}{+68} \\
27B student $-$ 27B public SQL & \ci{+2.6}{+0.8}{+4.5} & \ci{+1.3}{-1.0}{+3.5} & \ci{+15}{+5}{+26} & \ci{+6}{-5}{+17} \\
difference (9B $-$ 27B) & \ci{+12.6}{+8.5}{+16.7} & \ci{+19.5}{+14.9}{+24.3} & \ci{+30}{+11}{+48} & \ci{+46}{+26}{+67} \\
difference, part where both execute & \ci{+4.8}{+1.5}{+8.1} & \ci{+8.6}{+4.7}{+12.4} & \ci{+19}{+2}{+35} & \ci{+33}{+15}{+51} \\
27B SFT-256 $-$ public SQL (same number of updates) & \ci{+0.65}{-0.70}{+2.10} & \ci{+0.85}{-0.95}{+2.75} & -- & -- \\
difference, with SFT-256 as the 27B student & \ci{+14.5}{+10.7}{+18.4} & \ci{+19.9}{+15.5}{+24.4} & -- & -- \\
\bottomrule
\end{tabular}}
\caption{Supervision source by configuration. Paired family-clustered percentile bootstrap (seed 619, 2,000
resamples); each test request is its own family. Distilled models are five-checkpoint means on
the test set and cross-validated fold models on the 321; the SQL adapters are single checkpoints.}
\label{tab:supcfg}
\end{table*}

\section{Training exposure and compute}
\label{app:exposure}
Every trained model shares the same settings: QLoRA \citep{dettmers2023qlora} NF4, LoRA \citep{hu2022lora} $r=8$, $\alpha=16$, micro-batch 1, gradient accumulation
4, constant learning rate $5\times10^{-5}$. The models differ in rows, updates, tokens and initialization
(Table~\ref{tab:exposure}). Epochs (passes per row) = updates $\times$ 4 (rows per update) $\times$ pool share / rows, where the
pool share is the in-domain fraction of the training pool: 0.5 when the German, French and Italian translations of the
same catalog requests are mixed in, and 1 otherwise.

\paragraph{Compute and software.} The base checkpoints are Qwen3.8-27B revision 1d4bf0f and Qwen3.5-9B revision
c2022362 \citep{qwen2026modelcards}. All reported configurations share one fixed recipe; apart from the
update count, no hyperparameters were tuned, and the exploratory variants (such as adapter rank) are listed in
Appendix~\ref{app:levers}. Training and scoring used an HPC allocation of A100 GPUs, 6,383 A100
GPU-hours over the whole project including exploratory runs (the SFT-256 recipe over five folds
takes 51 of them); one NVIDIA GB10 workstation (at most 392 GPU-hours, an upper bound from wall-clock time); and a rented H100 for the
registered loss arms and the seed replication (about 5.7 GPU-hours). Software: transformers 5.10.1 for training and
5.17.0 for serving, PEFT 0.19.1, bitsandbytes 0.49.2, TRL 0.24.0, vLLM 0.29.0 \citep{kwon2023vllm}, llama.cpp
\citep{gerganov2023llamacpp} (a fork at commit 3b19c37) and Elasticsearch 9.2.3 \citep{elastic2025elasticsearch} with
Python client 9.2.0.

\paragraph{Exposure differences.} At 9B the public-SQL adapter had $4\times$ the updates of the distilled student
(256 vs 64), so the two are not matched in training amount; the smaller amount is on the winning side. The 27B distilled students had
$4\times$ the updates of the 9B student, a training pool that is half translations and about 6.2 against 1.07 epochs per
request, so the 27B-vs-9B contrast varies size, model generation and training amount at once. The lexical arm
(Appendix~\ref{app:lexical-details}) has 76.0k supervised tokens against 13.8k for its matched control.

\begin{table*}[tp]
\centering\small
\setlength{\tabcolsep}{2.2pt}
\begin{tabular}{@{}>{\raggedright\arraybackslash}p{2.45cm}>{\raggedright\arraybackslash}p{2.61cm}>{\raggedright\arraybackslash}p{1.89cm}>{\raggedright\arraybackslash}p{1.17cm}>{\raggedright\arraybackslash}p{1.75cm}>{\raggedright\arraybackslash}p{2.07cm}>{\raggedright\arraybackslash}p{1.80cm}l@{}}
\toprule
system & rows (in-domain + translated) & source request IDs & updates & epochs & supervised tokens & initialized from & seed \\
\midrule
SFT-256 & 166/\allowbreak 161/\allowbreak 169/\allowbreak 170/\allowbreak 170 + 437--465 & 162--171 & 256 & 3.0--3.2 & f0 26.8k + 27.1k & 27B base & 619 \\
fully-expanded & 701--741 ($\approx$77\,\% synthetic) + 488--518 & 164--175 catalog + 536--566 synthetic & 256 & 0.69--0.73 & f0 96.9k + 103.0k; f1--4 unknown & 27B base & 619 \\
correction stage & 21/22/18/24/23 & 21/22/18/24/23 (12--15 new) & +32 (288) & 5.3--7.1 & 6.8--7.3k & SFT-256 s619 & 619 \\
stage control (5 folds) & 21/22/18/24/23 original-target rows & 21/22/18/24/23 & +32 & 5.3--7.1 & 6.4--8.4k & SFT-256 s619 & 619 \\
place-expanded @64 & 187/\allowbreak 183/\allowbreak 187/\allowbreak 194/\allowbreak 193 & 177--186 & +64 (352) & 1.32--1.40 & 30.3--31.8k & 27B student & 619 \\
compact continuation @64 (f0) & 187 & 178 & +64 & 1.37 & 13.8k & 27B student & 619 \\
lexical arm @64 (f0) & 187 & 178 & +64 & 1.37 & 76.0k & 27B student & 619 \\
27B SQL adapter & 2,000 Spider rows & 1,024 presented, 0 catalog & 256 & 0.51 & 32.1k & 27B base & 619 \\
9B SQL adapter & 2,000 Spider rows & 1,024 presented, 0 catalog & \textbf{256} & 0.51 & 32.1k & 9B base & 619 \\
9B student & 239/\allowbreak 240/\allowbreak 242/\allowbreak 244/\allowbreak 247 & 241--250 & \textbf{64} & 1.04--1.07 & 13.0--13.8k & 9B base & 619 \\
\bottomrule
\end{tabular}
\caption{Exposure per trained system, from the trainer manifests. Per-fold values are f0/f1/f2/f3/f4. Tokens are
supervised tokens, in-domain + translated; s619: seed 619. ``unknown'': not recorded on disk. Seed-620 repeats use the same rows and counts. Bold: the 9B SQL adapter had four times
the updates of the 9B student, which nonetheless leads it by 15.2 points on the test set. Source request IDs count the original requests behind the training rows; a few near-identical requests share one row, so the 9B student trains on 239--247 rows that cover 241--250 requests (27B: 161--170 rows, 162--171 requests).}\label{tab:exposure}
\end{table*}

\section{Detailed serving measurements}
\label{app:serving}
Table~\ref{tab:cost-detail} gives the serving measurements behind the cost ratios (vLLM at concurrency 1 and 16,
the 4-bit 27B on llama.cpp, frontier API latency and price); the common-runtime llama.cpp comparison is panel C of
Table~\ref{tab:cost}.
\begin{table*}[tp]
\centering\small
\setlength{\tabcolsep}{2.5pt}
\begin{tabular}{@{}lrrr@{}}
\toprule
 & 9B student & 27B student & 27B/9B, or 9B$-$27B \\
\midrule
exact /321, +layer v2 & 214 & 230 & \ci{-16}{-28}{-4} \\
exact /321, +layer v3 & 226 & 237 & \ci{-11}{-23}{+1} \\
weights (GiB) & 17.72 & 51.23 & 2.89$\times$ \\
TTFT p50, conc.\ 1 (ms) & 208 & 644 & 3.1$\times$ \\
TPOT p50, conc.\ 1 (ms) & 82.0 & 235.2 & 2.87$\times$ \\
end-to-end p50, conc.\ 1 (s) & 3.28 & 10.86 & 3.31$\times$ \\
GPU-s/query, conc.\ 16 & 0.31 & 1.18 & \textbf{3.75$\times$} \\
requests/s, conc.\ 16 & 3.19 & 0.85 & 0.27$\times$ \\
\midrule
\multicolumn{4}{@{}l}{\emph{27B student, 4-bit (Q4\_K\_M) on llama.cpp}$^{b}$} \\
exact /321, raw (+v2, +v3): vLLM / Q4 & -- & 208 (230, 237) / 205 (227, 234) & \ci{-3}{-8}{+2} \\
\multicolumn{4}{@{}l}{\emph{fold~0 only: 16-bit / 4-bit, both on llama.cpp}} \\
weights (GiB) & -- & 50.91 / 15.66 & 3.25$\times$ \\
memory at ready (GiB) & -- & 49.4 / 16.3 & 3.0$\times$ \\
TTFT / e2e p50, conc.\ 1 (s) & -- & 0.57 / 10.5 $\to$ 0.27 / 4.4 & 2.4$\times$ e2e \\
requests/s, conc.\ 4 & -- & 0.21 / 0.46 & 2.2$\times$ \\
\midrule
\multicolumn{4}{@{}l}{\emph{frontier planners via OpenRouter, 321 requests, one in flight: wall p50 / p95 (s), USD per request}$^{c}$} \\
gpt-6-astra & \multicolumn{3}{r}{2.06 / 5.06, \$0.0090 (\$2.89 total), 56 output tokens} \\
gpt-5.6-sol & \multicolumn{3}{r}{4.07 / 9.82, \$0.0024 (\$0.76 total), 109 output tokens} \\
gpt-5.6-terra & \multicolumn{3}{r}{2.15 / 5.30, \$0.0021 (\$0.69 total), 64 output tokens} \\
kimi-k3 (teacher) & \multicolumn{3}{r}{2.71 / 32.78, \$0.0052 (\$1.67 total), 119 output tokens} \\
\bottomrule
\end{tabular}
\caption{Serving measurements; generation stops at the end of sequence (at most 1,536 new tokens). One run per configuration. TTFT: time
to first token; TPOT: time per output token. $^{b}$Q4\_K\_M (4.92 bits/weight) 
of the merged 27B student of each fold 
against the vLLM 16-bit 27B student, same scorer:
2 gains and 5 losses, \ci{-3}{-9}{+2} under the full layer, none separated. Merged: the adapter is folded into the
model weights. Weights, memory and latency: fold~0
only, so not comparable with the vLLM rows; on fold~0 the 16-bit llama.cpp build reproduces the vLLM result sets on 61/61, so we
attribute the Q4 differences to the 4-bit rounding.
$^{c}$Client-measured wall time per HTTPS request, including network and provider queueing; not comparable with the
local-GPU rows. Costs are OpenRouter \texttt{usage.cost} with the shared system prompt cached.
\sys{gpt-oss-120b} (local, GB10, sequential): 9.37 / 15.59\,s, 366 output tokens including thinking, no API cost.
}
\label{tab:cost-detail}
\end{table*}

\subsection{4-bit students against their 16-bit references}\label{app:quant9b}
Both students were merged per fold, quantized to Q4\_K\_M with llama.cpp and compared with the same adapters served
in 16 bits by vLLM. For the 9B, a 16-bit llama.cpp conversion gives 315/321 identical result sets (189 to 188 exact),
so on the 321 the change of runtime accounts for 1 of the 9 lost requests. On the test set, runtime and quantization are not
separated, because no 16-bit llama.cpp run was made. Of the 145 test-set cases where the 16-bit 9B is exact under the
layer and the 4-bit copy is not, 66 are invalid 4-bit queries (unbalanced parentheses, execution errors such as an
invented field, other parse failures).
\begin{table*}[tp]
\centering\small
\setlength{\tabcolsep}{3pt}
\resizebox{\textwidth}{!}{%
\begin{tabular}{@{}lccccc@{}}
\toprule
system (Q4\_K\_M vs bf16, five folds) & 321 raw & Q4 $-$ bf16 raw & Q4 $-$ bf16 +layer & identical result sets & test-set Q4 $-$ bf16 raw / +layer \\
\midrule
27B student & 205 / 208 & \ci{-3}{-8}{+2} & \ci{-3}{-9}{+2} & 308/321 & \ci{-1.8}{-5.0}{+1.2} / \ci{-0.2}{-3.6}{+3.4} \\
9B student & 180 / 189 & \ci{-9}{-18}{-1} & \ci{-9}{-17}{-1} & 286/321 & \ci{-12.0}{-18.0}{-6.0} / \ci{-19.6}{-27.2}{-12.2} \\
\bottomrule
\end{tabular}}
\caption{4-bit students (llama.cpp Q4\_K\_M) against their 16-bit (bf16) vLLM references with the same adapters. 321: requests,
family-clustered bootstrap. Test set: requests of 400, five-checkpoint means (181.6 vs 193.6 raw, 220.4 vs
240.0 with the layer, i.e.\ 3.0 points raw), each request its own family; the 27B entry is the 4-bit against 16-bit row of
Table~\ref{tab:ternary}.}
\label{tab:quant9b}
\end{table*}

\subsection{Ternary 27B student}\label{app:ternary}
Bonsai-2 27B \citep{prismml2026bonsai} is a ternary (three-valued weights) conversion of Qwen3.8-27B (7.2\,GB file). We unpacked it into a dense 16-bit checkpoint, trained the recipe of the 27B student on it unchanged (SFT-256 and the
correction stage), and served the unchanged ternary file plus a 0.23\,GB adapter in llama.cpp; on fold~0 the ternary
file and the dense checkpoint return identical result sets on all 61 development requests. Fold~0 was trained on the
GB10 and folds 1--4 on an H100. Holm correction runs over the eight comparisons per metric (raw or +layer).

\begin{table}[htbp]
\centering\small
\setlength{\tabcolsep}{3pt}
\resizebox{\columnwidth}{!}{%
\begin{tabular}{@{}lll@{}}
\toprule
Ternary student (five checkpoints) $-$ & raw & +layer \\
\midrule
untrained ternary model & $+52.6$ $[+39.6,\,+66.8]$ & $+81.6$ $[+66.2,\,+99.0]$ \\
untrained 16-bit 27B base & $+21.6$ $[+12.0,\,+31.0]$ & $+21.6$ $[+12.0,\,+32.0]$ \\
16-bit 27B student & $-2.6$ $[-7.8,\,+2.2]$ & $+3.6$ $[-2.2,\,+9.6]$ \\
4-bit 27B student & $-0.8$ $[-5.8,\,+4.0]$ & $+3.8$ $[-2.2,\,+9.6]$ \\
16-bit student adapter applied unchanged & $+1.6$ $[-5.0,\,+8.4]$ & $+10.6$ $[+3.0,\,+18.4]$ \\
Sol & $-4.4$ $[-13.0,\,+3.6]$ & $-9.4$ $[-17.0,\,-2.2]$ \\
Kimi-K3 & $-3.4$ $[-12.0,\,+4.4]$ & $-11.4$ $[-19.4,\,-3.8]$ \\
GPT-OSS-120B & $+16.6$ $[+7.6,\,+26.2]$ & $+15.6$ $[+5.8,\,+26.0]$ \\
\midrule
4-bit $-$ 16-bit 27B student & $-1.8$ $[-5.0,\,+1.2]$ & $-0.2$ $[-3.6,\,+3.4]$ \\
\bottomrule
\end{tabular}}
\caption{Test-set contrasts of the ternary 27B student (requests of 400). Test-set means: ternary student 214.6 raw /
267.6 with the layer; 4-bit 27B student 215.4 / 263.8. After Holm correction, the ternary student is not
distinguishable from the 16-bit or 4-bit student, is above the untrained models and GPT-OSS-120B, and with the layer
is below Sol (Holm $p=0.045$) and Kimi-K3 ($p=0.026$).}
\label{tab:ternary}
\end{table}

\paragraph{Hardware and development set.} Replacing the GB10 fold-0 checkpoint with its H100 retrain changes the
layered mean from 267.6 to 268.6 of 400. On the 321 the ternary student scores 204 raw against 167 for the untrained
ternary model ($+37$ $[+24,\,+51]$) and is $-4$ $[-15,\,+6]$ against the 16-bit 27B student.

\paragraph{Serving cost.} In the same llama.cpp build on the GB10 (fold~0, 64 prompts), the ternary student uses 2.31
GPU-seconds per request against 4.62 for the 4-bit 27B student at one request in flight (0.50$\times$), and 0.68$\times$
at four. Its server needs 9.6 instead of 17.6\,GiB once loaded (four parallel slots of 8,192 tokens), and it uses 109
instead of 190\,J of GPU energy per request at one request in flight. Its 95th-percentile latency at four requests in flight
is slightly worse (23.8 against 21.9\,s). At 16 requests in flight with a 256-token output cap, the ternary student needs 0.65$\times$ the GPU time of the 4-bit model.

\section{Additional diagnostic details}
\label{app:diagnostic-details}
\subsection{Executor replay}\label{app:executor} The  stored development scores of the 9B base give 158; re-executing the same 321 queries with the current executor gives 149. All nine differing requests are hybrid queries, which rank records with a neural
cross-encoder; device, scorer, configuration, model weights and code are ruled out as causes. We report 149, as for
every other system. On the test set, re-executing the 81 base queries that use the cross-encoder reproduces all 81
result sets.

\subsection{Rewrite-layer components}\label{app:layer-details}
The layer components are: P, place search (search a place name in every field that may hold it, with a guard
where the structured location could contradict it); A, amenity phrase variants, and A2, the same with five guards
(A2g2 narrows one of them); C, capacity; T1, include Studio listings in apartment requests; T2, restore description
text truncated from the consolidated \texttt{search\_text} field; U, a parser normalizer; and L, verified spelling
variants. A2 drops amenity phrasings that fail one of five guards: a negation (``no dishwasher''), a match inside a
longer word, an alternative value, an ill-formed inflection or a plural with a different sense (``bars''). A2g2, the
version used in the layer, narrows the plural guard. T2 searches the full description where the combined
\texttt{search\_text} field cuts it off. Layer v2 is P+T1+T2+A2g2; layer v3, the ``+layer'' of the main text, adds U and L.

\paragraph{Place search is the largest component on the development set.} On the 321, P is worth $+12$ to $+14$,
and its 95\,\% interval excludes zero for every planner that writes each place in a single field; test-set values are
in Table~\ref{tab:q2}. For the 27B student it turns 16 requests correct and 2 wrong. It rewrites 277 queries of
the fully-expanded student and changes no outcome, because that student already writes the expanded form.

\paragraph{Amenity variants are the largest component on the test set} (Table~\ref{tab:q2}). On the development set,
unguarded amenity variants (A) also broke empty-answer requests, for example by expanding ``no dishwasher'' into
``Dishwasher''; the guards of A2 keep every fix of A and cut the breaks of the 27B student from 7 to 2.

\paragraph{Two templates whose sign depends on the label policy.} T1 and T2 address two frequent patterns in a
census of the layered misses of the 27B student (extended appendix, Supplement). T1+T2 is \ci{+4}{+1}{+8} on the 27B
student, with zero breaks, but the older labels, which exclude Studio listings from apartment requests, flip it on
the same 321 to \ci{-4}{-8}{-1}. The sign is set by the label policy, not by the sample.

\paragraph{The syntax normalizer has no effect on the main catalog.} U removes \texttt{boolean\_and}/\texttt{boolean\_or} wrappers
that have one argument, which the grammar rejects. It is the identity on every grammar-valid query (checked on
5,896 queries) and changes no total on the main catalog. It matters only on other catalogs (Appendix~\ref{app:transfer}).

\paragraph{Spelling variants verified by execution.} Wording mismatches are the largest category among the 99
remaining misses (33). Candidate forms come from catalog text and Sol paraphrases that occur in the catalog, and
Sol judges them per concept; no labels are used. A first pilot verified forms item by item and broke about as many
requests as it fixed (27B student 230 to 229), mostly because a phrase also matched inside longer phrases: ``Dryer'' also matches ``Hair dryer''.
The adopted version executes each accepted (concept, field, form) as \texttt{match\_phrase(field, form)}, and the judge
sees every newly matched document in context; a form survives only if every new document passes (2,870 of 3,383
predicates kept). The 27B student reaches 237 (\ci{+7}{0}{+15}; 10 fixes / 3 breaks),
Sol 236. This acceptance rule was checked on the 321.

\subsection{Loss reweighting on the place-expanded rows (registered arms)}\label{app:dn1}
The place-expanded student writes place expansions without the guard that its targets carried (\S\ref{sec:absorb}).
These registered arms test whether the training loss gives the guard too little weight. All continue the fold-0
checkpoint of the 27B student for 64 updates on the same 187 place-expanded rows, with the
same initialization, batches and seed, and differ only in how much each target token counts in the loss; each is
scored on the 61 held-out fold-0 requests. Token cross-entropy (CE) is the reference;
decision-normalized cross-entropy ($L_{\mathrm{dec}}$) equalizes the loss across the decisions each target token
originates from; the placebo permutes its weights; other arms up-weight the guard tokens. A decision is, for
example, which field to search; $L_{\mathrm{dec}}$ gives each the same total weight, however many tokens it spans. The
\emph{placebo} shuffles the $L_{\mathrm{dec}}$ weights randomly among the tokens of each row, to test whether any
reweighting helps rather than this one. The token that opens a guard (the one opening
\texttt{boolean\_and(<alternative>, not(\ldots))}) is merged by the tokenizer
with the preceding comma, so weighting the guard tokens missed it. Guard use tracks the weight of the token: 0, 3, 6, 10 and 17 guarded held-out
queries at weights $\times0.23$, $\times0.26$, $\times0.61$, $\times1$ and $\times9.25$. Up-weighting it teaches the
guard (8 of 27 required guards, against 4 for CE) but drops five required place alternatives, so exact accuracy with the layer
does not rise (42 against 44).
\begin{table*}[tp]
\centering\small
\setlength{\tabcolsep}{3pt}
\resizebox{\textwidth}{!}{%
\begin{tabular}{@{}lcccccc@{}}
\toprule
arm (64 updates, fold 0, 61 requests) & weight of guard-opening token & required guards learned /27 & alternatives dropped & raw & +layer v3 & training prompts guarded \\
\midrule
token CE & $\times1.00$ & 4 & 1 & 41 & 44 & 30/88 \\
decision-normalized ($L_{\mathrm{dec}}$) & $\times0.23$ & 0 & 12 & 38 & 43 & 0/46 \\
placebo & $\times0.87$ & 5 & 8 & 39 & 42 & 39/83 \\
other guard tokens $\times3$ & $\times0.61$ & 2 & 4 & 39 & 42 & 27/90 \\
other guard tokens $\times10$ & $\times0.26$ & 0 & 10 & 37 & 41 & 9/78 \\
guard-opening + other guard tokens $\times10$ & $\times2.66$ & 3 & 7 & 39 & 43 & 15/55 \\
guard-opening token only $\times10$ & $\times9.25$ & 8 & 5 & 40 & 42 & 79/90 \\
guard-opening + alternative-opening token $\times10$ & $\times8.61$ & 8 & 6 & 38 & 42 & 69/77 \\
\bottomrule
\end{tabular}}
\caption{Registered reweighting arms on the place-expanded rows (one seed, fold 0). Alternatives dropped: required
place alternatives that the arm omits. Training prompts: guarded among emitting queries on the rows with guarded targets. That is,
on the rows whose target has a guard, the queries of the arm that include the guard, out of those that expand the
place. Contrasts against
CE (paired family bootstrap, 48 families): $L_{\mathrm{dec}}$ \ci{-1}{-3}{0} with the layer; guard-opening token only
\ci{-2}{-5}{0} with the layer, \ci{-1}{-3}{0} raw.}
\label{tab:dn1}
\end{table*}

\subsection{Five-fold compact continuation for the place-expanded student}\label{app:q9}
The fold-0 compact continuation (same number of updates, original targets) is the pre-registered control behind H3b/H3c;
folds 1--4 extend it to all five folds (test E9a).
\begin{table}[htbp]
\centering\small
\setlength{\tabcolsep}{4pt}
\resizebox{\columnwidth}{!}{%
\begin{tabular}{@{}lrcccc@{}}
\toprule
fold & $n$ & 321 raw & 321 +layer v3 & test-set raw & test set +layer v3 \\
\midrule
0 & 61 & \ci{+7}{0}{+15} & \ci{-1}{-4}{+2} & \ci{-1}{-14}{+12} & \ci{-14}{-26}{-3} \\
1 & 74 & \ci{0}{-8}{+8} & \ci{-1}{-7}{+4} & \ci{+6}{-5}{+17} & \ci{-3}{-13}{+7} \\
2 & 62 & \ci{-1}{-5}{+3} & \ci{-4}{-8}{-1} & \ci{-4}{-14}{+6} & \ci{-1}{-10}{+7} \\
3 & 61 & \ci{0}{-5}{+5} & \ci{-2}{-6}{+2} & \ci{+4}{-9}{+17} & \ci{-20}{-33}{-8} \\
4 & 63 & \ci{-3}{-7}{0} & \ci{-6}{-12}{-2} & \ci{0}{-13}{+13} & \ci{-8}{-20}{+3} \\
\midrule
pooled / five-checkpoint mean & 321 & \ci{+3}{-11}{+17} & \ci{-14}{-25}{-4} & \ci{+1.0}{-8.2}{+10.2} & \ci{-9.2}{-17.2}{-1.4} \\
\bottomrule
\end{tabular}}
\caption{Place-expanded student minus compact continuation (same number of updates), per fold. 321: requests, family-clustered
bootstrap; place-expanded 202/221 and compact continuation 199/235 (raw / v3). Test set: requests of 400, request bootstrap;
place-expanded 214.0/258.2, compact continuation 213.0/267.4 five-checkpoint means. E9a, the registered test-set test, is the
raw five-checkpoint mean: $+0.2$ points $[-2.0,\,+2.5]$ (Holm $p=1.0$); with the layer it is $-2.3$ $[-4.3,\,-0.3]$.}
\label{tab:q9}
\end{table}

\subsection{Targets with verified spelling variants (fold-0 pilot)}\label{app:lexical-details}
The verified spelling variants of the layer also yield supervision. We passed the training rows of the 27B student through
the layer and kept only rows still exact under the verified labels. The \emph{lexical arm} trains 187 such rows on
fold~0 for 64 updates from the 27B student (76k supervised tokens against 13.8k for the compact continuation, so
the same number of updates but more supervised tokens).

On the 61 fold-0 development requests the arm answers 31 exactly, against 35 for the 27B student, 33 for the compact
continuation and 40 for the place-expanded student (\S\ref{sec:place}). Against the 27B student it makes 9 gains and 13 losses, 12 of them syntactically incomplete queries. 17 of
61 queries are malformed: 8 reached the 2,048-token cap and 9 ended below it while still incomplete; the median output
is 102 tokens against a mean of 511, a long tail rather than uniform lengthening, and several malformed outputs end in
repetition loops \citep{holtzman2020curious}; grammar-constrained decoding \citep{scholak2021picard} is a natural
remedy.

\section{Decomposition of the 9B layer interaction (H2)}
\label{app:h2decomp}
The test-set H2 interaction (9B student layer gain minus the 9B base, $+4.60$ points) is decomposed exactly
over joint raw-validity cells (a query is valid if it executes; generation errors and truncations are invalid).
The four cells are defined by whether the raw queries of student and base are valid. Each cell is weighted by its share of (checkpoint, request) pairs, the cells sum
to the total, and the
intervals resample requests with all checkpoints kept together (2,000 resamples, seed 619).

\begin{table}[htbp]
\centering\small
\resizebox{\columnwidth}{!}{%
\begin{tabular}{@{}lrrr@{}}
\toprule
raw query valid? (student / base) & weight & contribution, pts [95\,\%] & share of H2 [95\,\%] \\
\midrule
valid / valid & 0.842 & \ci{+3.80}{+1.75}{+6.05} & 82.6\,\% $[56,\,116]$ \\
valid / invalid & 0.098 & \ci{+1.40}{+0.25}{+2.75} & 30.4\,\% $[6,\,62]$ \\
invalid / valid & 0.041 & \ci{-0.60}{-1.25}{-0.15} & $-13.0$\,\% $[-43,\,-3]$ \\
invalid / invalid & 0.020 & $0.00$ & 0\,\% \\
\bottomrule
\end{tabular}}
\caption{Decomposition of the test-set H2 interaction ($+4.60$ points $[+2.15,\,+7.20]$). The student-valid /
base-invalid share is 26.8\,\% on folds 1--4 alone and 12.5\,\% for the development interaction on the 321. The layer
rewrites 91--100\,\% of queries in every cell, so whether it rewrote a query does not explain the split.
}
\label{tab:h2decomp}
\end{table}

\section{Public SQL as a contrast}
\label{app:bird}
We applied the same LoRA recipe (QLoRA NF4, rank 8, learning rate $5\times10^{-5}$, one pass of 250 updates) to 1,000
human-written gold queries from the BIRD training split \citep{li2023bird} that run without error, and scored
execution accuracy on all 1,534 questions of the BIRD development split (release \texttt{dev\_20240627}, with the
provided evidence, greedy decoding; training and development databases are disjoint). These targets are human SQL
rather than teacher queries, from one seed and one checkpoint, so they test the recipe, not distillation.

\begin{center}\small
\begin{tabular}{@{}lrr@{}}\toprule
BIRD dev, execution accuracy (\%) & Base & + LoRA \\\midrule
Qwen3.8-27B (16-bit) & 63.6 & 64.8 \\
Bonsai-2 27B (ternary) & 53.0 & 60.8 \\
Sol (API, separate run) & 59.2 & -- \\
\bottomrule\end{tabular}
\end{center}

On the 16-bit base the gain is small and not distinguishable from zero ($+1.24$ points $[-0.52,\,+3.06]$). On the
ternary base it recovers most of the conversion loss ($+7.82$ $[+5.67,\,+9.91]$, the one pre-registered test of this
run) but stays below the untrained 16-bit model it was converted from ($-2.74$ $[-4.69,\,-0.72]$), the reverse of the catalog \dsl{}, where the
ternary student exceeds that model by 5.4 points. Neither tripling the training rows (3,000 rows, 750 updates) nor
training on the SQL of a stronger teacher, where its result matched the gold result, changed this: every trained ternary
student stays 2.7--3.7 points below the untrained 16-bit base, and the 16-bit base gains $+0.72$ $[-1.11,\,+2.54]$ from
3,000 rows. The untrained 16-bit base already scores above Sol here. Where the
base model already writes the target language, the recipe mainly restores what compression removed; its large gains
come where the language is proprietary.

\end{document}